\documentclass[11pt]{article}
\usepackage[preprint]{acl}
\usepackage{times}
\usepackage{latexsym}
\usepackage[T1]{fontenc}
\usepackage[utf8]{inputenc}
\usepackage{microtype}
\usepackage{booktabs,amsmath}
\newcommand{\seqwin}[1]{\begingroup\setlength{\fboxsep}{1.2pt}\colorbox{figteal!16}{#1}\endgroup}
\newcommand{\jointwin}[1]{\begingroup\setlength{\fboxsep}{1.2pt}\colorbox{figorange!17}{#1}\endgroup}
\usepackage{graphicx}
\usepackage{tikz}
\usetikzlibrary{arrows.meta,positioning,fit}
\definecolor{figblue}{RGB}{40,92,145}
\definecolor{figteal}{RGB}{27,126,112}
\definecolor{figorange}{RGB}{190,103,38}
\definecolor{figink}{RGB}{34,48,64}
\definecolor{figmuted}{RGB}{99,113,128}
\definecolor{figline}{RGB}{214,224,234}

\title{Same Transcript, Different Feedback:\\ How Audio Language Models Correct Learners' Spoken French}
\author{Yanzhang Wang$^{1}$ \quad Junchi Yao$^{2}$ \quad Yi XU$^{1}$ \quad Lijie Hu$^{2}$\\[3pt]
{\small $^{1}$Institute of Cultural and Creative Industry, Shanghai Jiao Tong University}\\
{\small $^{2}$Mohamed bin Zayed University of Artificial Intelligence}}

\begin{document}
\addtocontents{toc}{\protect\setcounter{tocdepth}{-1}}
\maketitle

\begin{abstract}
Audio language models (ALMs) increasingly support language tutoring, yet they can give conflicting feedback even when they faithfully transcribe the same learner error. We introduce \textbf{ParleFix}, a spoken French benchmark comprising 476 learner recordings and 1,100 synthetic recordings across six error categories. Evaluating seven ALMs across two interaction formats, we uncover a discrepancy between conventional evaluation metrics and successful correction. All seven models improve their reference edit matching rates under joint processing, yet two repair fewer sentences. To explain this discrepancy, we propose \textbf{Verdict--Span--Replacement (VSR)}, a framework that decomposes corrective feedback into error detection, span selection, and replacement generation. Our causal interventions reveal that increasing a model's tendency to report errors does not necessarily improve correction, whereas expanding the selected span increases repair success by a factor of 3.4 on a targeted set of failed edits. Building on these insights, we develop \textbf{ReEdit}, a selective revision strategy that improves sentence repair without increasing false alarms in our controlled evaluation. Our findings provide a framework for diagnosing and improving the reliability of ALMs in language tutoring.
\end{abstract}

\section{Introduction}
Audio language models (ALMs) support a growing range of language learning tasks, from assessing pronunciation and fluency \citep{parikh25_slate} to giving personalized feedback on speech \citep{liu-etal-2026-unlocking}. For spoken grammatical error correction, an ALM tutor must identify a learner's mistake and show how to fix it \citep{bryant-etal-2023-survey,li-wang-2024-detection}. A transcription error can disrupt this process \citep{lu-etal-2022-assessing}. If the tutor silently corrects the mistake during transcription, it loses the very evidence it needs to explain the error. Researchers have trained recognizers to preserve learner errors \citep{michot-etal-2024-error-preserving} and used transcript prompts to improve end-to-end correction \citep{qian2025scaling}. Yet it remains unclear how reliably a tutor corrects an error it transcribes faithfully.

Existing benchmarks assess how ALMs follow spoken instructions across turns \citep{gosai-etal-2026-audio-multichallenge,liu-etal-2026-audioagentbench}. We ask whether the timing of a feedback request changes the advice learners receive even when transcripts agree. In Figure~\ref{fig:question}, Qwen3-Omni faithfully transcribes \emph{une taxi} but corrects \emph{une} to \emph{un} only when asked during transcription. Asked one turn later, it accepts the error. Both outcomes recur across sessions, so consistency alone cannot distinguish reliable correction from a persistent miss.

\begin{figure}[t]
\centering
\includegraphics[width=.99\linewidth]{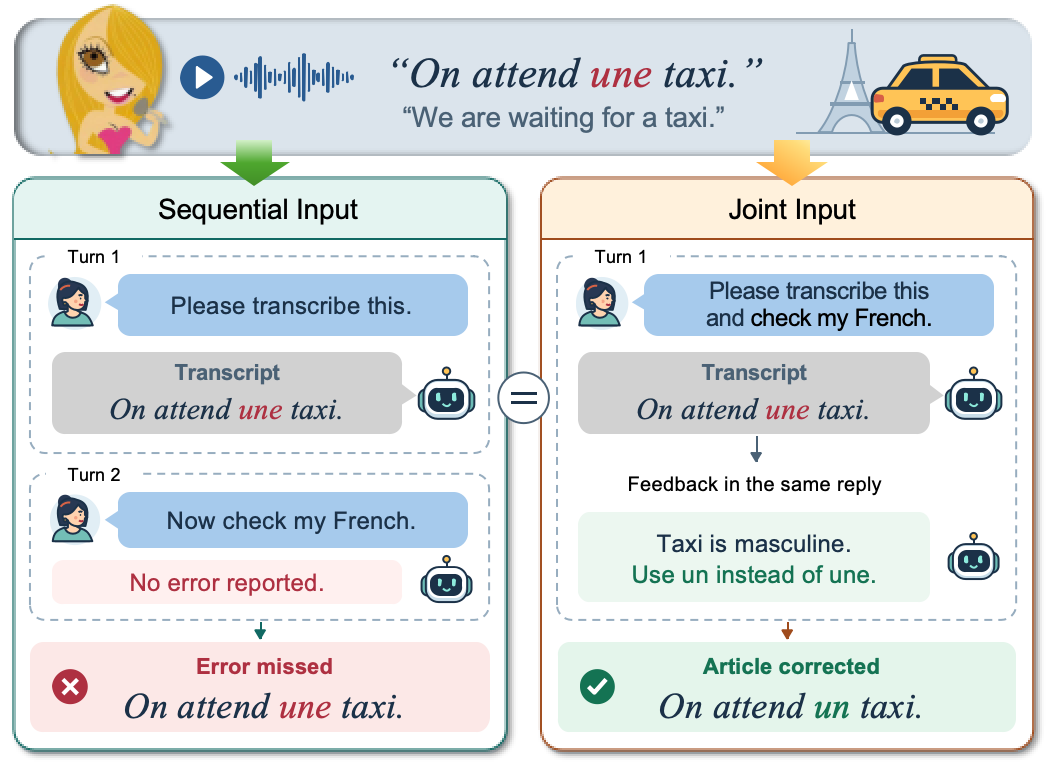}
\caption{An example of conflicting feedback. Qwen3-Omni transcribes \emph{une taxi} in both formats. In both sessions, Joint corrects \emph{une} to \emph{un} while Sequential accepts it. Prompts are shortened.}
\label{fig:question}
\end{figure}
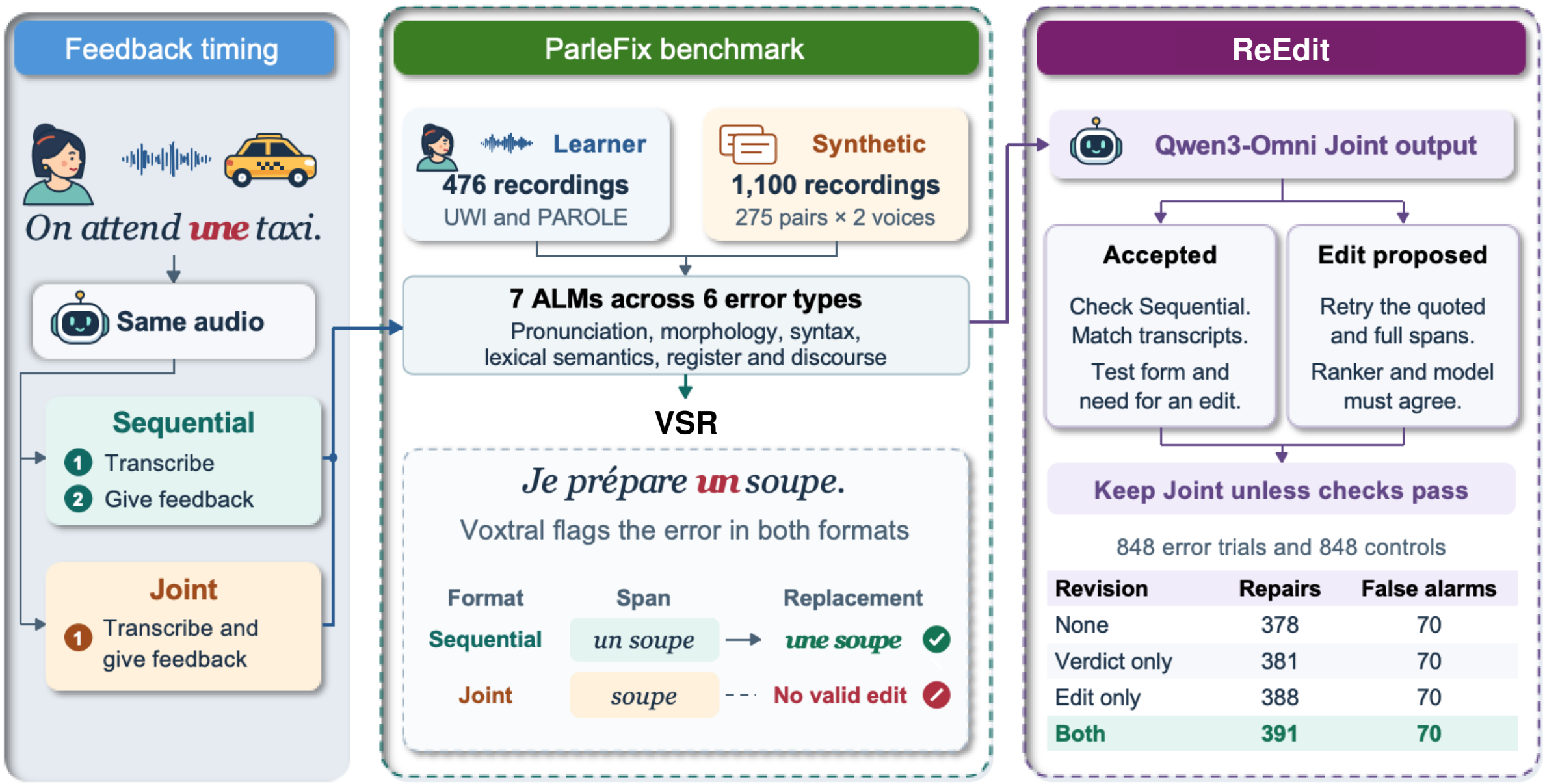
\begin{figure*}[t]
\centering
\begin{tikzpicture}
\node[inner sep=0pt,outer sep=0pt] (pipeline) {\includegraphics[width=.99\textwidth]{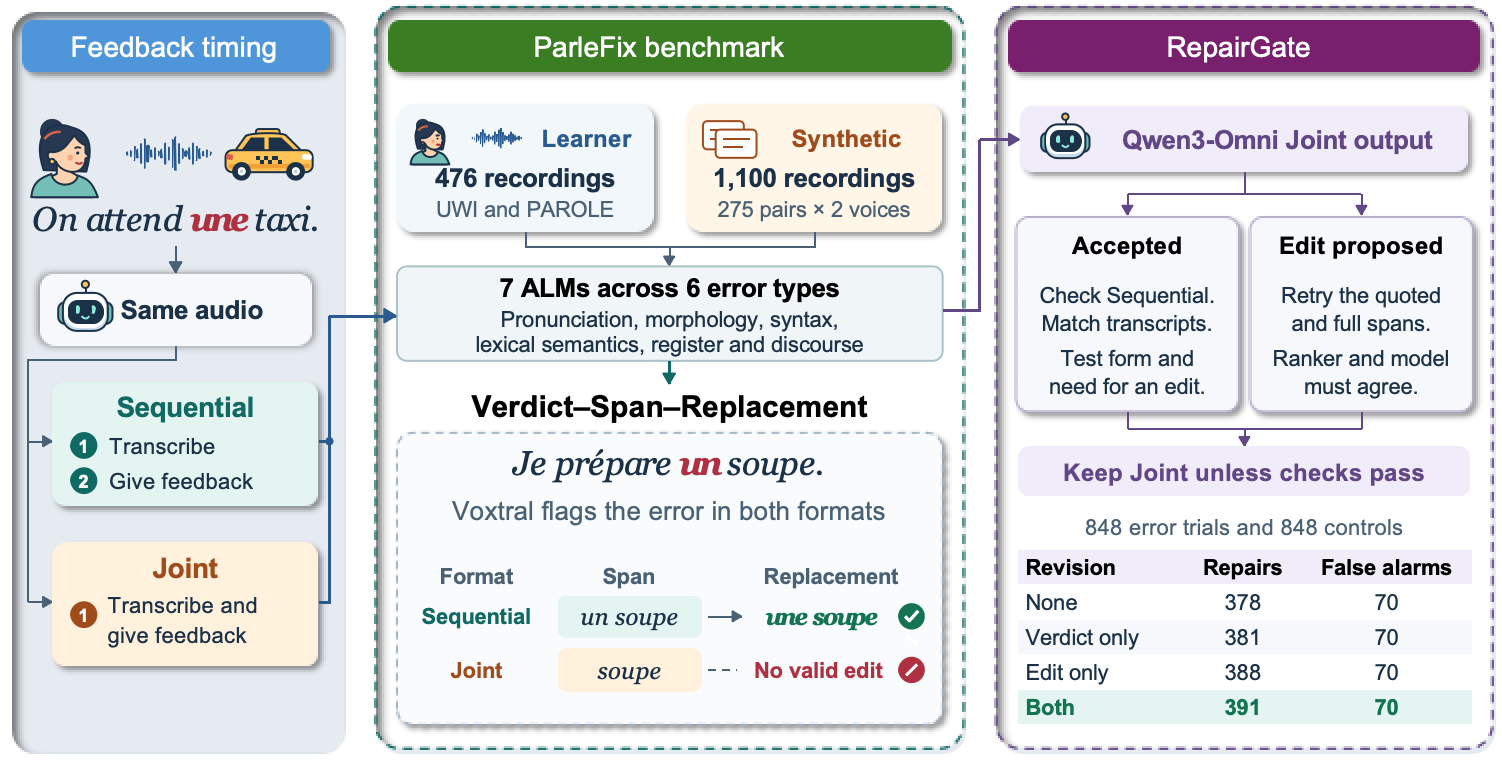}};
\begin{scope}[shift={(pipeline.south west)}]
\begin{scope}[x={(pipeline.south east)},y={(pipeline.north west)}]
\definecolor{revisionheader}{RGB}{118,32,107}
\fill[revisionheader] (.76,.913) rectangle (.89,.963);
\node[white,font=\sffamily\bfseries\small] at (.828,.938) {ReEdit};
\fill[white] (.30,.442) rectangle (.60,.490);
\node[font=\sffamily\bfseries\small] at (.446,.467) {VSR};
\end{scope}
\end{scope}
\end{tikzpicture}
\caption{Feedback evaluation and revision pipeline. We request feedback during transcription (Joint) or one turn later (Sequential). ParleFix tests seven ALMs across six error types in learner and synthetic speech. In the VSR example, Voxtral flags the error but cannot fix \emph{un} by replacing only \emph{soupe}. ReEdit checks verdicts and compares local and full rewrites, adding 13 net repairs without more false alarms.}
\label{fig:data}
\end{figure*}

To address this issue, we introduce \textbf{ParleFix}, a benchmark for corrective feedback on spoken French across six error categories. It combines 476 recordings of spontaneous learner speech with 1,100 synthetic recordings pairing erroneous sentences with corrected controls. These pairs let us test whether tutors correct errors while leaving correct sentences intact. As Figure~\ref{fig:data} shows, we evaluate seven ALMs across repeated sessions in two formats that reflect how learners can seek feedback during speaking practice. In the \emph{Sequential} format, learners can check what the model heard before requesting feedback in the next turn. In the \emph{Joint} format, they request a transcript and feedback together for immediate review.

A tutor can correct \emph{une taxi} by replacing the article alone or the entire noun phrase. Both edits yield the same sentence, though only one may match the reference edit. We therefore apply each proposed edit to the original script. On the shared controlled set, all seven models match more reference edits under Joint, yet two repair fewer sentences.

Our \textbf{Verdict--Span--Replacement (VSR)} framework traces three decisions: whether to flag an error, which words to quote, and how to replace them. In \emph{Je prépare un soupe}, a tutor may detect the gender error yet quote only \emph{soupe}, leaving the article \emph{un} outside the edit. Even when two spans permit the same repair, the choice of span can affect what the model generates.

Intervening separately on verdicts and spans reveals why detection alone may not improve correction. Steering Qwen3-Omni elicits 22 additional error reports but yields one fewer repair overall. With Voxtral's verdict fixed, widening the span nearly doubles repairs.

We therefore propose \textbf{ReEdit}, which uses internal model signals to decide when to revise Joint feedback. For accepted sentences, it checks Sequential corrections. For eligible edits, it compares rewrites of the original span and the full transcript.

Our contributions are threefold.
\begin{itemize}
\setlength{\itemsep}{2pt}
\item \textbf{ParleFix} measures transcription fidelity, transcript stability, feedback stability, and exact repair. Repeated sessions distinguish persistent misses from consistent corrections, while executing edits reveals when higher reference scores conceal fewer repairs.
\item \textbf{VSR} decomposes corrective feedback into three distinct decisions: error detection, span selection, and replacement generation. This framework provides a systematic way to characterize how ALMs fail to correct faithfully transcribed errors and to identify where targeted interventions can improve feedback.
\item \textbf{ReEdit} translates these diagnostic insights into a selective revision strategy that improves correction accuracy without increasing false alarms in our evaluation. It offers a practical approach to improving the reliability of ALM-based tutoring by targeting individual decisions in the correction process.
\end{itemize}

\section{Related Work}
\subsection{Grammatical Error Correction in Speech}
In writing, a tutor can point to the words that justify a correction \citep{fei-etal-2023-enhancing}. In speech, a recognizer may substitute the intended wording for what the learner actually said. Across eight recognizers, \citet{park-2026-intent} found that systems with lower word error rates tended to mask more mispronunciations. Silent grammatical corrections pose a similar risk by removing the evidence a tutor needs to explain a change. \citet{michot-etal-2024-error-preserving} addressed this problem by training a recognizer that preserved more of young learners' errors.

With the original wording preserved, error taxonomies and controlled sentence pairs can reveal which constructions a model struggles to correct \citep{bryant-etal-2017-automatic,koyama-etal-2025-targeted}. To explain a low score, however, we need to know where correction failed. \citet{li-wang-2024-detection} separate detection from correction in text, while \citet{lu-etal-2022-assessing} trace how recognition errors propagate through spoken correction systems. What remains unclear is why correction fails even when an ALM faithfully transcribes the error. Distinguishing missed errors from ineffective edits requires tracing what the model does after transcription.

\subsection{Reliability of Audio Language Models}
Audio benchmarks assess how well models recognize and interpret speech \citep{wang-etal-2025-audiobench,chen-etal-2026-voicebench}. Multi-turn benchmarks examine how earlier exchanges shape later responses \citep{gosai-etal-2026-audio-multichallenge,liu-etal-2026-audioagentbench}. In tutoring, we can vary when the learner requests feedback while keeping the recording fixed.

Interpreting the result requires deciding what counts as agreement \citep{raj-etal-2026-consistency,ljapunov-etal-2026-deriving}. Two replies can agree by missing the same error, while different edits can yield the same correct sentence. Matching a single reference edit may reward only one. Applying both edits tests sentence repair. Comparing verdicts, spans and replacements helps explain failures. We therefore designed \textbf{ParleFix} to test whether feedback timing changes which errors an ALM detects and repairs even when its transcripts agree.

\section{The ParleFix Benchmark}

\subsection{Recordings and Controls}

\paragraph{Learner recordings.} After screening as described in Appendix~\ref{sec:details}, we retained 240 recordings from UWI \citep{peters-2006-uwi} and 236 from PAROLE \citep{hilton-2009-annotation}. Following work on learner corpora \citep{granger-2003-error-tagged}, we use CHAT transcripts and all annotated error spans in our six categories. For utterances without such spans, GPT-4o-mini proposes candidates from the transcript and activity context.

\paragraph{Controlled sentence pairs.}
Two synthetic voices render 275 error--control pairs covering morphology (85), syntax (85), lexical semantics (50), register (28) and discourse (27). Pronunciation uses learner recordings only. Appendix~\ref{sec:details} details synthesis and listening checks.

\subsection{Diagnosis and Repair Targets}

Models transcribe speech, give a verdict and report each error's span, category and correction. We score diagnosis on 740 learner targets across 470 recordings. The AI-assisted review described in Appendix~\ref{sec:reference} identified 194 defensible written edits in 155 recordings. As Table~\ref{tab:inventory} shows, adding 550 synthetic errors yields 744 repair targets before repeats. Controls contribute to fidelity and stability.

\section{Experimental Setup}
\label{sec:setup}
\begin{table*}[!t]
\centering\fontsize{8}{9}\selectfont
\setlength{\tabcolsep}{1pt}
\renewcommand{\arraystretch}{1.00}
\renewcommand{\seqwin}[1]{\begingroup\setlength{\fboxsep}{0.9pt}\colorbox{figteal!16}{#1}\endgroup}
\renewcommand{\jointwin}[1]{\begingroup\setlength{\fboxsep}{0.9pt}\colorbox{figorange!17}{#1}\endgroup}
\setlength{\aboverulesep}{1.8pt}
\setlength{\belowrulesep}{1.8pt}
\begin{tabular*}{\linewidth}{@{\extracolsep{\fill}}ll*{8}{c}@{}}
\toprule
& & \multicolumn{2}{c}{\textbf{Transcript Fidelity}} & \multicolumn{2}{c}{\textbf{Transcript Stability}} & \multicolumn{2}{c}{\textbf{Feedback Stability}} & \multicolumn{2}{c}{\textbf{Exact Repair Rate}} \\
\cmidrule(lr){3-4}\cmidrule(lr){5-6}\cmidrule(lr){7-8}\cmidrule(l){9-10}
\textbf{Model} & \textbf{Error type} & Seq. & Joint & Seq. & Joint & Seq. & Joint & Seq. & Joint \\
\midrule
\multicolumn{10}{c}{\textbf{Open- Source Models}} \\
\midrule
\textbf{Voxtral Small 24B} & \textbf{Overall} & \seqwin{\textbf{78.14}} & \textbf{77.54} & \seqwin{\textbf{69.45}} & \textbf{67.54} & \seqwin{\textbf{67.40}} & \textbf{58.37} & \textbf{9.50} & \jointwin{\textbf{14.05}} \\
 & Pronunciation & \seqwin{60.38} & 59.15 & 26.89 & \jointwin{27.12} & \seqwin{23.73} & 22.88 & -- & -- \\
 & Morphology & \seqwin{65.09} & 64.76 & \seqwin{51.71} & 50.42 & \seqwin{41.50} & 38.53 & 6.64 & \jointwin{13.11} \\
 & Syntax & \seqwin{68.88} & 66.93 & \seqwin{55.89} & 54.73 & \seqwin{46.18} & 32.77 & 15.27 & \jointwin{18.97} \\
 & Lexicon & \seqwin{67.35} & 65.85 & \seqwin{57.87} & 51.85 & \seqwin{56.13} & 44.44 & \seqwin{8.17} & 7.78 \\
 & Register & 79.70 & \jointwin{80.18} & 60.87 & \jointwin{64.13} & \seqwin{57.47} & 41.30 & 11.21 & \jointwin{21.55} \\
 & Discourse & 87.68 & \jointwin{87.96} & \seqwin{67.50} & 63.29 & \seqwin{68.75} & 49.37 & 4.92 & \jointwin{8.20} \\
\addlinespace[2.5pt]
\textbf{Phi-4 Multimodal} & \textbf{Overall} & \textbf{70.71} & \jointwin{\textbf{73.23}} & \textbf{65.98} & \jointwin{\textbf{66.11}} & \seqwin{\textbf{25.45}} & \textbf{22.29} & \textbf{0.14} & \jointwin{\textbf{1.14}} \\
 & Pronunciation & \seqwin{56.15} & 55.89 & \seqwin{18.64} & 18.27 & \seqwin{6.90} & 0.96 & -- & -- \\
 & Morphology & 57.40 & \jointwin{60.54} & 43.27 & \jointwin{48.14} & \seqwin{19.01} & 17.39 & 0.00 & \jointwin{0.55} \\
 & Syntax & \seqwin{61.72} & 61.55 & 52.88 & \jointwin{53.73} & \seqwin{22.97} & 19.78 & 0.26 & \jointwin{1.79} \\
 & Lexicon & 48.04 & \jointwin{60.24} & \seqwin{50.47} & 46.11 & \seqwin{23.19} & 12.95 & 0.00 & 0.00 \\
 & Register & \seqwin{75.50} & 73.72 & \seqwin{61.11} & 55.42 & 10.13 & \jointwin{14.46} & 0.00 & \jointwin{5.71} \\
 & Discourse & 76.21 & \jointwin{79.00} & 63.75 & \jointwin{66.67} & 11.54 & \jointwin{16.67} & \seqwin{0.83} & 0.00 \\
\addlinespace[2.5pt]
\textbf{Qwen3-Omni} & \textbf{Overall} & \seqwin{\textbf{78.71}} & \textbf{78.07} & \seqwin{\textbf{73.03}} & \textbf{70.67} & \seqwin{\textbf{66.07}} & \textbf{61.45} & \textbf{8.85} & \jointwin{\textbf{12.49}} \\
 & Pronunciation & \seqwin{59.47} & 59.11 & \seqwin{20.17} & 19.49 & 12.17 & \jointwin{15.25} & -- & -- \\
 & Morphology & \seqwin{65.79} & 65.05 & \seqwin{54.67} & 51.42 & \seqwin{46.13} & 42.90 & 6.83 & \jointwin{10.51} \\
 & Syntax & 68.16 & \jointwin{68.55} & \seqwin{61.07} & 60.61 & \seqwin{47.81} & 46.13 & 11.41 & \jointwin{16.26} \\
 & Lexicon & \seqwin{65.31} & 63.97 & \seqwin{48.85} & 45.16 & \seqwin{42.06} & 38.25 & 11.28 & \jointwin{13.62} \\
 & Register & \seqwin{84.47} & 82.49 & \seqwin{72.83} & 69.23 & 54.35 & \jointwin{56.04} & 9.17 & \jointwin{12.50} \\
 & Discourse & \seqwin{88.44} & 87.69 & \seqwin{78.75} & 77.50 & \seqwin{70.89} & 37.50 & 4.13 & \jointwin{6.61} \\
\midrule
\multicolumn{10}{c}{\textbf{Closed-Source Models}} \\
\midrule
\textbf{GPT-Audio-1.5} & \textbf{Overall} & \textbf{74.78} & \jointwin{\textbf{78.43}} & \textbf{86.45} & \jointwin{\textbf{91.54}} & \textbf{84.66} & \jointwin{\textbf{85.75}} & \textbf{14.25} & \jointwin{\textbf{17.25}} \\
 & Pronunciation & 58.23 & \jointwin{61.31} & 68.91 & \jointwin{73.73} & 54.62 & \jointwin{61.86} & -- & -- \\
 & Morphology & 64.85 & \jointwin{64.93} & 80.45 & \jointwin{85.47} & 75.92 & \jointwin{81.10} & 12.59 & \jointwin{15.56} \\
 & Syntax & 69.32 & \jointwin{70.68} & 80.74 & \jointwin{89.24} & 77.03 & \jointwin{77.78} & 16.55 & \jointwin{19.95} \\
 & Lexicon & 64.93 & \jointwin{67.75} & 75.58 & \jointwin{87.62} & 71.43 & \jointwin{77.62} & 21.83 & \jointwin{22.62} \\
 & Register & 61.54 & \jointwin{78.79} & 78.26 & \jointwin{90.48} & 82.42 & \jointwin{84.52} & 12.73 & \jointwin{21.82} \\
 & Discourse & 84.32 & \jointwin{87.74} & \seqwin{92.50} & 90.91 & \seqwin{82.50} & 75.32 & 0.00 & \jointwin{0.82} \\
\addlinespace[2.5pt]
\textbf{Gemini 3 Flash} & \textbf{Overall} & \textbf{82.85} & \jointwin{\textbf{83.68}} & \textbf{87.17} & \jointwin{\textbf{89.08}} & \textbf{77.57} & \jointwin{\textbf{85.52}} & \textbf{25.50} & \jointwin{\textbf{31.36}} \\
 & Pronunciation & \seqwin{67.88} & 66.75 & \seqwin{68.07} & 66.39 & 45.38 & \jointwin{64.71} & -- & -- \\
 & Morphology & \seqwin{72.98} & 72.69 & 79.04 & \jointwin{83.00} & 66.01 & \jointwin{75.64} & 19.34 & \jointwin{29.44} \\
 & Syntax & 74.43 & \jointwin{76.61} & 80.81 & \jointwin{82.21} & 69.26 & \jointwin{76.85} & 39.23 & \jointwin{42.62} \\
 & Lexicon & 71.39 & \jointwin{73.82} & 76.04 & \jointwin{82.03} & 63.59 & \jointwin{76.04} & 10.08 & \jointwin{15.50} \\
 & Register & 88.91 & \jointwin{89.55} & 82.61 & \jointwin{86.81} & 65.22 & \jointwin{79.12} & 36.13 & \jointwin{42.02} \\
 & Discourse & \seqwin{90.51} & 90.46 & 83.75 & \jointwin{86.25} & 68.75 & \jointwin{80.00} & \seqwin{30.33} & 25.41 \\
\addlinespace[2.5pt]
\textbf{Gemini 3.5 Flash} & \textbf{Overall} & \textbf{83.68} & \jointwin{\textbf{83.94}} & \textbf{94.60} & \textbf{94.60} & \textbf{88.06} & \jointwin{\textbf{91.48}} & \textbf{34.52} & \jointwin{\textbf{37.89}} \\
 & Pronunciation & 68.48 & \jointwin{68.75} & \seqwin{91.53} & 78.15 & 69.49 & \jointwin{79.83} & -- & -- \\
 & Morphology & \seqwin{73.71} & 73.42 & \seqwin{92.02} & 91.48 & 84.05 & \jointwin{87.50} & 36.30 & \jointwin{37.87} \\
 & Syntax & 75.74 & \jointwin{76.82} & 91.58 & \jointwin{91.95} & 81.48 & \jointwin{85.23} & 39.86 & \jointwin{44.20} \\
 & Lexicon & 74.79 & \jointwin{75.14} & \seqwin{91.16} & 88.43 & 80.00 & \jointwin{83.33} & 8.56 & \jointwin{15.56} \\
 & Register & \seqwin{90.19} & 90.03 & \seqwin{95.65} & 91.21 & 84.78 & \jointwin{89.01} & 54.17 & \jointwin{55.00} \\
 & Discourse & \seqwin{90.13} & 89.99 & 91.25 & \jointwin{98.75} & 80.00 & \jointwin{83.75} & 43.44 & \jointwin{46.72} \\
\addlinespace[2.5pt]
\textbf{Qwen3.8 Omni Flash} & \textbf{Overall} & \textbf{79.31} & \jointwin{\textbf{80.44}} & \textbf{85.91} & \jointwin{\textbf{86.64}} & \textbf{67.31} & \jointwin{\textbf{74.10}} & \textbf{15.32} & \jointwin{\textbf{21.20}} \\
 & Pronunciation & 57.05 & \jointwin{60.33} & 49.58 & \jointwin{55.56} & 13.56 & \jointwin{35.90} & -- & -- \\
 & Morphology & 64.68 & \jointwin{66.76} & 76.77 & \jointwin{78.41} & 53.71 & \jointwin{63.35} & 15.99 & \jointwin{17.75} \\
 & Syntax & 70.25 & \jointwin{71.39} & 74.83 & \jointwin{76.95} & 47.75 & \jointwin{57.63} & 15.17 & \jointwin{32.34} \\
 & Lexicon & 66.29 & \jointwin{68.38} & \seqwin{77.88} & 76.74 & 50.70 & \jointwin{62.79} & \seqwin{17.39} & 11.07 \\
 & Register & 86.51 & \jointwin{86.67} & 83.70 & \jointwin{86.36} & 51.65 & \jointwin{62.50} & 23.28 & \jointwin{39.66} \\
 & Discourse & \seqwin{89.66} & 89.14 & 87.50 & 87.50 & 47.50 & \jointwin{56.25} & 0.82 & \jointwin{4.10} \\
\bottomrule
\end{tabular*}
\caption{Model performance overall and by error type (\%). Joint raises the overall Exact Repair Rate for all seven models, with consistent gains in morphology, syntax and register. Feedback Stability rises for all four API models but falls for all three open-weight models. Shading marks higher scores. Pronunciation has no written repair target.}
\label{tab:main}
\end{table*}

\begin{table*}[t]
\centering\small
\setlength{\tabcolsep}{1.5pt}
\begin{tabular*}{\linewidth}{@{\extracolsep{\fill}}l*{9}{c}@{}}
\toprule
&\multicolumn{5}{c}{\textbf{Shared across models} ($N=848$)}&\multicolumn{4}{c}{\textbf{Matching transcripts}}\\
\cmidrule(lr){2-6}\cmidrule(l){7-10}
&\multicolumn{2}{c}{Exact edit}&\multicolumn{3}{c}{Sentence repair}& &\multicolumn{3}{c}{Sentence repair}\\
\cmidrule(lr){2-3}\cmidrule(lr){4-6}\cmidrule(l){8-10}
\textbf{Model} & Seq. & Joint & Seq. & Joint & $\Delta$ & $N$ & Seq. & Joint & $\Delta$\\
\midrule
Voxtral Small 24B & 92 & \jointwin{140} & 221 & \jointwin{256} & $+35$ & 638 & 176 & \jointwin{184} & $+8$ \\
Phi-4 Multimodal & 1 & \jointwin{10} & \seqwin{218} & 167 & $-51$ & 628 & \seqwin{172} & 129 & $-43$ \\
Qwen3-Omni & 89 & \jointwin{126} & 312 & \jointwin{378} & $+66$ & 814 & 345 & \jointwin{392} & $+47$ \\
\midrule
GPT-Audio-1.5 & 129 & \jointwin{161} & 390 & \jointwin{449} & $+59$ & 808 & 424 & \jointwin{464} & $+40$ \\
Gemini 3 Flash & 256 & \jointwin{314} & 445 & \jointwin{473} & $+28$ & 860 & \seqwin{499} & 492 & $-7$ \\
Gemini 3.5 Flash & 343 & \jointwin{383} & 420 & \jointwin{473} & $+53$ & 858 & 481 & \jointwin{499} & $+18$ \\
Qwen3.8 Omni Flash & 139 & \jointwin{219} & \seqwin{439} & 425 & $-14$ & 920 & \seqwin{464} & 441 & $-23$ \\
\bottomrule
\end{tabular*}
\caption{Exact edit matches and successful sentence repairs. On the 424 shared recordings, all seven models match more reference edits under Joint, yet Phi-4 and Qwen3.8 Omni Flash repair fewer sentences. Restricting each model to recordings with four identical transcripts reveals gains for four models and losses for three. $N$ counts trials per format, and $\Delta$ is Joint minus Sequential.}
\label{tab:sentences}
\end{table*}

\subsection{Models and Interaction Formats}

We use temperature 0.6 and top-$p$ 0.95 for the three open-weight models in Table~\ref{tab:main} and request zero temperature for all four API models in both formats. Qwen3-Omni uses the 30B-A3B-Instruct Thinker.

Sequential retains the audio and transcript for a second turn. Joint requests both tasks at once. Both require a correction and rationale for each clear error, with identical fields and no reference answers, labels or suggested edits. We keep audio and register cues fixed across two repeats per format (6,304 sessions per model), pairing first valid outputs by recording and repeat. Table~\ref{tab:coverage} counts retries within sessions.

\subsection{Evaluation Measures}
\paragraph{Transcript fidelity.} We report $100(1-E/N)$, where $E$ counts word substitutions, deletions and insertions against the CHAT transcript or script and $N$ counts reference words.

\paragraph{Stability.}
We report the percentage of recordings with agreement across two valid sessions per format \citep{hosxe-etal-2026-slp-bench}. Transcripts must match in normalized words. Feedback must match in verdict and unordered sets of normalized span, category and replacement triples.

\paragraph{Exact repair rate.}
We divide explicit matches by target observations with valid diagnoses in both formats. One span must contain the other as a contiguous word sequence. Normalized replacements must match. We score categories separately. Equation~\ref{eq:repair} counts a sentence as repaired if any single edit yields the control.

\paragraph{Error types.}
Each recording counts once per annotated type for fidelity and stability. Type scores exclude controls. An error recording can contribute to several types. Exact repair counts eligible targets. Overall scores pool observations. We compute Joint minus Sequential before rounding.

\subsection{Comparison Sets and Uncertainty}
We compare sentence repairs on 424 of 550 script--voice pairs with complete error and control outputs across models, formats and repeats (848 error trials per format). Within each model, we separately analyze the output-selected subset with four identical normalized transcripts. For controlled speech, we report pointwise 95\% percentile intervals from 10,000 paired bootstrap draws of script families, keeping voices, formats and repeats together.

\section{Benchmark Results}
\label{sec:results}
In \S\ref{sec:matches}, Joint raises Exact Repair Rate by 1.00--5.88 points. Yet \S\ref{sec:executed} shows that two models repair fewer sentences, and \S\ref{sec:repeated} shows how stable feedback can conceal repeated misses.

\subsection{Joint Raises Exact Repair Rates}\label{sec:matches}
Table~\ref{tab:main} reports one run per model. All 14 API runs in Appendix~\ref{sec:coverage} favor Joint on pooled exact repair and feedback stability. For \emph{Il refuse partir}, Voxtral twice inserts \emph{de} silently under Sequential. Joint preserves the error and explicitly recommends \emph{de partir} both times.

Joint improves exact repair in all 21 comparisons for morphology, syntax and register. Morphology accounts for 58 of Gemini 3 Flash's 87 extra matches and syntax for 69 of Qwen3.8 Omni Flash's 86. Table~\ref{tab:main} shows more variable effects for lexical and discourse errors. For discourse, Gemini 3 Flash loses six matches while Gemini 3.5 Flash gains four.

\subsection{More Matches Can Hide Fewer Repairs}\label{sec:executed}
On the shared recordings in Table~\ref{tab:sentences}, Voxtral and Qwen3-Omni repair more sentences despite lower transcript fidelity and stability. Phi-4 shows the reverse. For Qwen3.8 Omni Flash, 79 of 80 extra matches occur on sentences both formats already repair. Joint often brings the edit closer to the annotation without changing what the learner reads in the corrected sentence.

Even when all four transcripts match, Joint yields more repairs for four models and fewer for three. GPT-Audio-1.5 gains 40 repairs and Phi-4 loses 43. Thus even a fixed transcript leaves room for both gains and losses at the feedback stage.

\begin{figure*}[t]
\centering
\definecolor{radSeq}{HTML}{3F7178}
\definecolor{radJoint}{HTML}{AA6252}
\definecolor{radPaper}{HTML}{ECF1F5}
\definecolor{radInk}{HTML}{283D4D}
\definecolor{radPh}{HTML}{94ABC3}
\definecolor{radMo}{HTML}{89B4AA}
\definecolor{radSy}{HTML}{E9B784}
\definecolor{radLe}{HTML}{B49ABC}
\definecolor{radPr}{HTML}{D79891}
\definecolor{radDi}{HTML}{C7BB81}
\begin{tikzpicture}[
  font=\sffamily\fontsize{7}{7.4}\selectfont,text=radInk,
  every node/.style={inner sep=0pt,outer sep=0pt},
  line join=round,
  seqline/.style={draw=radSeq,line width=.88pt,dash pattern=on 2.4pt off 1.5pt},
  jointline/.style={draw=radJoint,line width=.83pt},
  seqpoint/.style={fill=radSeq,draw=white,line width=.28pt},
  jointpoint/.style={fill=white,fill opacity=.91,draw=radJoint,line width=.63pt}]
\foreach \offset/\model/\seqradii/\jointradii in {
  0.00/Voxtral/{0.30373,0.53118,0.59111,0.71849,0.73563,0.88000}/{0.29288,0.49314,0.41946,0.56889,0.52870,0.63190},
  4.04/Qwen3-Omni/{0.15583,0.59049,0.61199,0.53832,0.69565,0.90734}/{0.19525,0.54909,0.59044,0.48959,0.71736,0.48000},
  8.08/GPT-Audio-1.5/{0.69916,0.97178,0.98595,0.91429,1.05495,1.05600}/{0.79186,1.03814,0.99556,0.99352,1.08190,0.96416},
  12.12/Gemini 3 Flash/{0.58084,0.84487,0.88649,0.81401,0.83478,0.88000}/{0.82824,0.96816,0.98362,0.97327,1.01275,1.02400}}{
  \begin{scope}[xshift=\offset cm]
    \node[font=\sffamily\bfseries\fontsize{9.2}{10}\selectfont] at (0,2.10) {\model};
    \fill[radPaper] (0,0) circle (1.28);
    \node at (90:1.585) {Pronunciation};
    \node[rotate=-60] at (30:1.59) {Morphology};
    \node[rotate=60] at (-30:1.59) {Syntax};
    \node at (-90:1.605) {Lexical semantics};
    \node[rotate=-60,align=center] at (-150:1.72) {Pragmatics\\\& register};
    \node[rotate=60] at (150:1.59) {Discourse};
    \foreach \r [count=\i] in \seqradii {\coordinate (s\i) at ({150-60*\i}:\r);}
    \foreach \r [count=\i] in \jointradii {\coordinate (j\i) at ({150-60*\i}:\r);}
    \fill[radSeq!80!radPaper,opacity=.15] (s1)--(s2)--(s3)--(s4)--(s5)--(s6)--cycle;
    \fill[radJoint!72!radPaper,opacity=.115] (j1)--(j2)--(j3)--(j4)--(j5)--(j6)--cycle;
    \foreach \r in {.32,.64,.96}{\draw[white,line width=.43pt] (0,0) circle (\r);}
    \foreach \ang/\tone in {90/radPh,30/radMo,-30/radSy,-90/radLe,-150/radPr,150/radDi}{
      \draw[white,line width=.43pt] (0,0) -- (\ang:1.28);
      \draw[\tone,line width=1.55pt] ({\ang-28}:1.345) arc[start angle={\ang-28},delta angle=56,radius=1.345];
    }
    \draw[seqline] (s1)--(s2)--(s3)--(s4)--(s5)--(s6)--cycle;
    \draw[jointline] (j1)--(j2)--(j3)--(j4)--(j5)--(j6)--cycle;
    \foreach \i in {1,...,6}{
      \path[seqpoint] (s\i) circle (1.27pt);
      \path[jointpoint] (j\i) circle (1.16pt);
    }
  \end{scope}
}
\begin{scope}[xshift=6.06cm,yshift=-2.115cm,font=\sffamily\footnotesize]
  \draw[seqline] (-2.10,0) -- (-1.40,0);
  \path[seqpoint] (-1.75,0) circle (1.48pt);
  \node[anchor=west] at (-1.26,0) {Sequential};
  \draw[jointline] (.55,0) -- (1.25,0);
  \path[jointpoint] (.90,0) circle (1.28pt);
  \node[anchor=west] at (1.39,0) {Joint};
\end{scope}
\end{tikzpicture}
\caption{Feedback stability by error type. Joint raises discourse scores for Gemini 3 Flash and lowers Voxtral’s.}
\label{fig:radars}
\end{figure*}
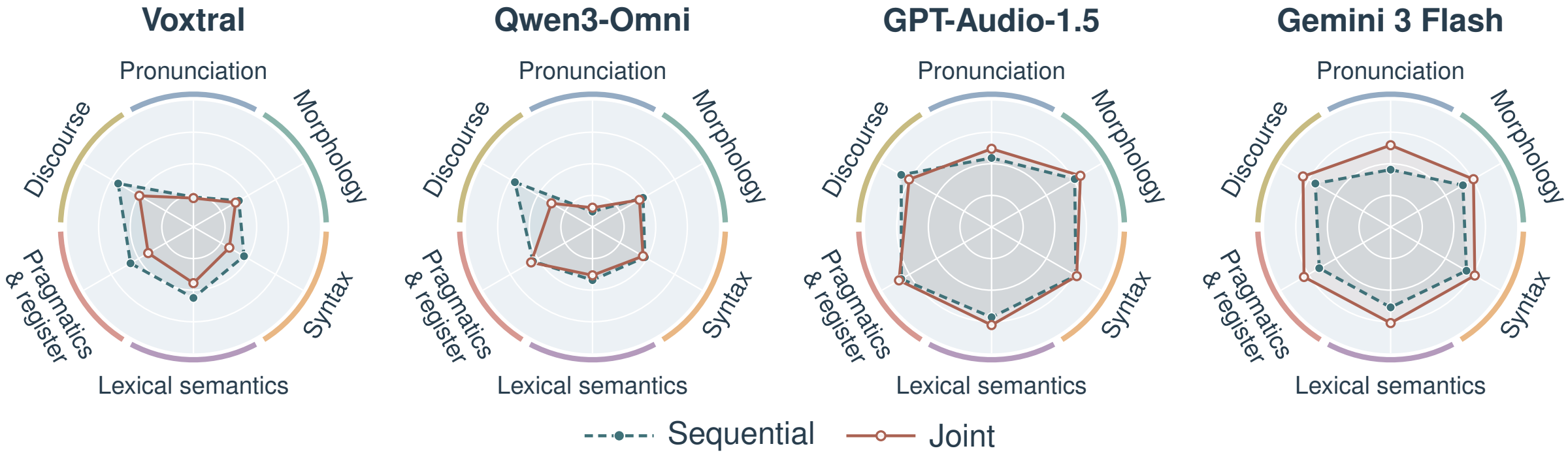

\begin{table*}[t]
\centering\small
\setlength{\tabcolsep}{3pt}
\begin{tabular*}{\linewidth}{@{\extracolsep{\fill}}lrrcrrrr@{}}
\toprule
& & & \multicolumn{3}{c}{\textbf{Both formats flag an error}} & & \\
\cmidrule(lr){4-6}
\textbf{Model} & Trials & Verdict & Both flag & No usable span & Usable, failed & Repaired & $\Delta$\\
\midrule
Qwen3-Omni & 423 & $+36$ & 271 & $4\to10$ & $31\to26$ & $237\to272$ & $\mathbf{+35}$\\
Voxtral & 423 & $+12$ & 254 & $40\to64$ & $30\to16$ & $191\to193$ & $\mathbf{+2}$\\
\midrule
Voxtral, new draws & 392 & $+15$ & 259 & $34\to54$ & $21\to20$ & $207\to203$ & $\mathbf{-4}$\\
\bottomrule
\end{tabular*}
\caption{VSR breakdown of repair gains. Unusable spans offset most of Voxtral's verdict gain. Verdict counts net acceptance-to-repair switches. Rows 1--2 share trials. Row 3 requires faithful transcription only for Voxtral.}
\label{tab:paths}
\end{table*}

\subsection{Lower Stability Can Accompany Better Correction}\label{sec:repeated}

Joint raises feedback stability for all four API models but lowers it for all three open-weight models. Figure~\ref{fig:radars} breaks down stability by error type for four models. A tutor can become less consistent because it stops repeating a mistake or because it no longer reproduces a successful correction.

To distinguish these outcomes, we partition agreements on $N$ controlled error recordings into repeated misses $M$, identical successful repairs $C$ and other agreements $O$. With $\Delta$ denoting Joint minus Sequential, the change in feedback stability in percentage points is
\begin{equation}\label{eq:agreement}
\Delta\mathrm{FS}=\frac{100}{N}(\Delta M+\Delta C+\Delta O).
\end{equation}
Under Joint, Qwen3-Omni and Voxtral repeat more successful repairs. Overall agreement still falls because the drop in repeated misses outweighs the gains in the other two categories. Table~\ref{tab:agreement} shows the opposite for Phi-4. Fewer consistent repairs account for its entire decline. Understanding these divergent outcomes requires tracing how individual correction decisions contribute to successful repairs.

\section{Decomposing Sentence Repair}
\label{sec:mechanism}

\textbf{VSR} separates error reporting, span selection and replacement. Section~\ref{sec:span-feasibility} shows how span choice limits repair. Section~\ref{sec:verdict-gains} explains why Voxtral loses most of its verdict gain. The first two rows of Table~\ref{tab:paths} cover 423 trials from 250 recordings in 37 families with faithful transcripts across both models and formats.

\subsection{Span Choice Constrains Repair}\label{sec:span-feasibility}
Let $D$ contain proposed edits $(q,c)$ whose quote $q$ occurs once in script $x=\ell q r$. For control $y$, we test whether an edit succeeds and whether any replacement could succeed on its span.
\begin{align}
R(D;x,y)&=\mathbf{1}[\exists(q,c)\in D:\ell c r=y],\label{eq:repair}\\
\mathcal F(q;x,y)&=\mathbf{1}[\exists c'\in\Sigma^*:\ell c'r=y].\label{eq:span}
\end{align}
All strings are normalized word sequences. The quote fixes the prefix $\ell$ and suffix $r$. A replacement may be empty. A report has a usable span if any quote in $D$ has $\mathcal F=1$. If no span is usable, changing replacements alone cannot help. In Figure~\ref{fig:data}, quoting only \emph{soupe} leaves \emph{un} outside the edit, so $\mathcal F=0$.

Even a usable span can lead to a failed edit. For \emph{Il lui va rendre son vélo}, Voxtral proposes \emph{va lui rendre} twice. Sequential replaces \emph{lui va rendre}. Joint replaces only \emph{lui va}, duplicating \emph{rendre}. Its span permits repair with \emph{va lui}.

\begin{figure*}[t]
\centering
\begin{tikzpicture}[x=1mm,y=1mm,font=\sffamily\footnotesize,text=figink,
  every node/.style={inner sep=0pt},tick/.style={font=\sffamily\scriptsize,text=figmuted},
  value/.style={fill=white,inner xsep=.6pt,font=\sffamily\scriptsize,anchor=south},
  gridline/.style={draw=figline,line width=.32pt,dash pattern=on 1.1pt off 1pt}]
\definecolor{barblue}{HTML}{A3CAE3}
\definecolor{barrose}{HTML}{E9AAA4}
\definecolor{whisker}{HTML}{5B508A}
\foreach \x/\titletext in {0/{(A) Before the verdict},82/{(B) Generating the replacement}}{
  \begin{scope}[shift={(\x,0)}]
    \node[font=\sffamily\small\bfseries] at (42,40.5) {\titletext};
    \foreach \y in {6,12,18,24}{\draw[gridline] (9,\y)--(76,\y);}
    \draw[figmuted!70,line width=.35pt] (9,25.5)--(9,0)--(76,0);
  \end{scope}}
\node[rotate=90,font=\sffamily\scriptsize] at (0,12.75) {Shift (logits)};
\foreach \y/\v in {0/0,6/0.2,12/0.4,18/0.6,24/0.8}
  \node[tick,anchor=east] at (7.7,\y) {\v};
\foreach \x/\name in {20/{Swap $S$},42.5/{Restore $T$},65/{Induced $T$ only}}
  \node at (\x,-3.1) {\name};
\foreach \x/\col/\mu/\lo/\hi in {
  15.6/barblue/0.535/0.329/0.750,24.4/barrose/0.455/0.352/0.557,
  38.1/barblue/0.201/0.137/0.275,46.9/barrose/0.158/0.121/0.196,
  60.6/barblue/0.341/0.193/0.496,69.4/barrose/0.303/0.232/0.377}{
  \fill[\col] (\x-3.85,0) rectangle (\x+3.85,30*\mu);
  \draw[whisker,line width=.62pt] (\x,30*\lo)--(\x,30*\hi)
    (\x-1.35,30*\lo)--(\x+1.35,30*\lo) (\x-1.35,30*\hi)--(\x+1.35,30*\hi);
  \node[value] at (\x,30*\hi+0.7) {\mu};}
\begin{scope}[shift={(82,0)}]
  \node[rotate=90,font=\sffamily\scriptsize] at (0,12.75) {Matches (out of 187)};
  \foreach \y/\v in {0/0,6/30,12/60,18/90,24/120}
    \node[tick,anchor=east] at (7.7,\y) {\v};
  \foreach \x/\name/\n in {20/{Early only}/41,42.5/{Late only}/8,65/{Both}/112}{
    \node at (\x,-3.1) {\name};
    \filldraw[fill=barblue,draw=figblue!70,line width=.26pt] (\x-8.25,0) rectangle (\x-.55,.2);
    \fill[barrose] (\x+.55,0) rectangle (\x+8.25,.2*\n);
    \node[value] at (\x-4.4,.9) {1};
    \node[value] at (\x+4.4,.2*\n+.7) {\n};}
\end{scope}
\foreach \x/\col/\name in {10/barblue/{Verification ($n=136$)},44/barrose/{Additional ($n=710$)},93/barblue/{Mask instruction},127/barrose/{Mask quotation}}{
  \fill[\col] (\x,32.3) rectangle (\x+4.5,35.1);
  \node[anchor=west,font=\sffamily\scriptsize] at (\x+5.8,33.7) {\name};}
\end{tikzpicture}
\caption{How attention swaps affect Voxtral’s verdicts and masking affects its replacements. (A) Restoring feed-forward outputs $T$ reduces the effect of swapping attention outputs $S$ (95\% family bootstrap intervals). (B) Masking quotations vs.\ instructions in both periods yields 112 vs.\ 1 identical replacements in 187 pairs (exploratory).}
\label{fig:blocks}
\end{figure*}
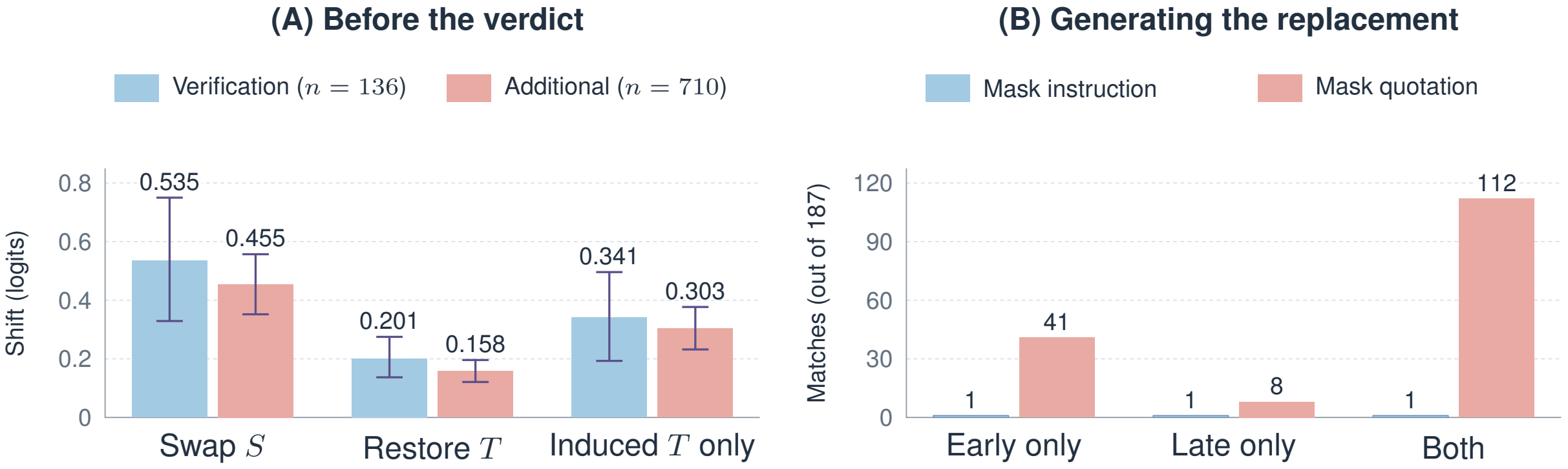

\subsection{Span Errors Offset Verdict Gains}\label{sec:verdict-gains}
Let $V$ be the net gain from acceptance-to-repair switches. When both formats flag the error, count failures without a usable span ($U$) and despite one ($W$). Uncertain verdicts contribute zero net repairs in Table~\ref{tab:paths}. Summing trial successes from Equation~\ref{eq:repair} gives the net change in repairs
\begin{equation}\label{eq:decomp}
\Delta R=\underbrace{V}_{\mathrm{Verdict}}-\underbrace{\Delta U}_{\mathrm{Span}}-\underbrace{\Delta W}_{\mathrm{Replacement}}.
\end{equation}
Verdict gains improve sentence repair only when $V>\Delta U+\Delta W$. Qwen3-Omni gains 36 repairs at the verdict and 35 overall. Voxtral gains 12 at the verdict and avoids 14 replacement failures, but 24 extra span failures leave only two net repairs. All 24 arise from quotes omitting necessary changes. Unusable spans also increase on new draws.

The two editing decisions often fail together. Among 254 trials where both formats flag the error, Voxtral gains 22 repairs and loses 32 under Joint. As Appendix~\ref{sec:scopeaudit} shows, recovering 22 of those losses requires changing both the span and the replacement. Only four of the 22 losses in the reverse direction require both changes.

\section{Intervening on Correction Decisions}
\label{sec:paths}
In \S\ref{sec:verdict-test}, steering Qwen3-Omni with a sparse autoencoder elicits 22 more error reports but yields one fewer repair. By contrast, widening the quoted span while keeping the verdict fixed nearly doubles Voxtral's repairs in \S\ref{sec:span-test}. We use these findings in \S\ref{sec:revisit} to design \textbf{ReEdit}, which improves sentence repair without increasing false alarms on the shared trials.

\subsection{More Flags Need Not Mean More Repairs}\label{sec:verdict-test}

\paragraph{Intervention timing.}
Exchanging Qwen3-Omni's layer 38 states before the verdict shifts the error margin toward Joint by 1.22 logits. With verdict, span and category fixed, the mean absolute shift in reference repair log probability is only 0.021. Intervening at replacement generation raises it to 0.274, as Appendix~\ref{sec:intervention} shows.

\paragraph{Recovery of missed repairs.}
With matching transcripts retaining the target span, Sequential misses and Joint repairs recur on new draws in 18 of 26 Qwen3-Omni cases and six of 23 Voxtral cases. Forcing the first verdict token to \emph{error} recovers 17 and three repairs, respectively. The attention transfer in Appendix~\ref{sec:voxdesign} recovers 11 for Qwen3-Omni and none for Voxtral.

\paragraph{Tracing the decision in Voxtral.}
We screen blocks on 32 script families and verify the selected layers on 17 others. The contrast in Appendix~\ref{sec:voxdesign} measures how much an intervention shifts the error margin for erroneous speech relative to its paired control.

On the 136 verification trials in Table~\ref{tab:component}, exchanging attention outputs at layers 15--19 shifts this contrast by 0.535 logits. Figure~\ref{fig:blocks}A shows that restoring feed-forward outputs at layers 35--39 reduces the shift to 0.201. Transferring only their induced changes recovers 0.341. Directly swapping these downstream outputs shifts the contrast by 0.869, yet repairs rise only from 49 to 50 and false alarms from one to three.

\paragraph{Verdicts trigger edits.}
In the replay described in Appendix~\ref{sec:voxdesign}, 120 of 122 Sequential misses recur. Swapping downstream outputs triggers 18 reports but only six repairs. Under matched draws, forcing the verdict alone reproduces all 18 repair outcomes and 16 feedback signatures. The same result holds for all 15, 14 and 19 newly triggered reports in three successive Qwen3-Omni runs on faithful transcripts. In all three runs, screening for copying raises both repairs and false alarms, as Appendix~\ref{sec:preview} shows.

\subsection{Wider Spans Improve Sentence Repair}\label{sec:span-test}

For Voxtral's 122 misses, we force an error verdict and retain the first predicted category. With two draws per span, full quotations nearly double repairs from 59 to 110 across 244 trials. Even where the original span permits repair, successes rise from 36 to 62 across 124 trials.

\paragraph{Access to the quoted span.}
We mask the quotation during intervening fields, replacement generation or both, using equal numbers of instruction tokens as controls. Full quotations yield more repairs in every condition in Appendix~\ref{sec:window}. Masking both periods reduces repairs for both spans. The prespecified test leaves unclear whether it narrows the gap between them.

Figure~\ref{fig:blocks}B compares 187 valid pairs. Masking instructions in both periods yields identical replacements in one pair. Masking the quotation instead raises that count to 112. In 28 cases the replacement works only for the full sentence and in one only locally. This exploratory result suggests that the quoted words guide generation.

\subsection{ReEdit}
\label{sec:revisit}

\begin{table}[t]
\centering\footnotesize\setlength{\tabcolsep}{2pt}
\begin{tabular*}{\linewidth}{@{\extracolsep{\fill}}lrrrr@{}}
\toprule
Revisit & Repairs & Gain & Loss & Alarms \\
\midrule
Original Joint & 378 & -- & -- & 70\\
Verdict only & 381 & 3 & 0 & 70\\
Edit only & 388 & 13 & 3 & 70\\
Both & \textbf{391} & 16 & 3 & 70\\
\bottomrule
\end{tabular*}
\caption{ReEdit ablation on Qwen3-Omni. Revising both adds 13 net repairs. False alarms stay at 70/848.}
\label{tab:deploy}
\end{table}

\paragraph{Full rewrites recover more failed edits.}
We retry 67 failed Qwen3-Omni edits with faithful transcripts and usable spans, holding the audio, transcript, verdict, category and draw fixed. Quoting the full transcript more than triples repairs from five to 17, recovering 13 cases and losing only one.

\paragraph{Criteria for revision.}
Always accepting an available rewrite gains 22 repairs but loses 36 across 563 executable reports on errors. \textbf{ReEdit} keeps the Joint answer $J$ unless two checks favor the Sequential answer $S$ or a fresh edit $e$.
\begin{equation}\label{eq:reedit}
\widehat{a}=
\begin{cases}
 S & \text{if } B \text{ and } \min(f,n)>0,\\
 J[e] & \text{if } H \text{ and } e_{\mathrm{rank}}=e_{\mathrm{check}}=e,\\
 J & \text{otherwise.}
\end{cases}
\end{equation}
$B$ holds when Joint accepts the sentence and Sequential proposes one executable edit whose input or output matches the Joint transcript. The layer-38 scores $f,n$ test the spoken form and need for correction. Both must favor the error version.

$H$ holds when Joint proposes one executable edit. We retry the original span and the full transcript. We return $J[e]$ only if the ranker and Qwen3-Omni select the same fresh edit. We freeze the model and fit predictors in five folds by script family. Held-out families informed earlier design choices, as detailed in Appendix~\ref{sec:selective}.

\paragraph{More repairs without more false alarms.}
On the shared trials in Table~\ref{tab:deploy}, \textbf{ReEdit} raises Qwen3-Omni's sentence repairs from 378 to 391 while leaving the same 70 controls flagged. Of the 16 new repairs, three overturn incorrect acceptances, four fix unusable spans and nine improve edits where the original span already permitted repair.

All three losses involve discourse. The gain of 13 repairs persists when we hold out both script families and the test voice, though false alarms rise by one.

Among 424 recordings, \textbf{ReEdit} retains all 171 repeated repairs and adds ten. Identical successful feedback rises from 133 to 136. Offering only full rewrites ties the repair count with one fewer agreement. Table~\ref{tab:selective-controls} shows that omitting the necessity check leaves repairs and false alarms unchanged.

\section{Conclusion}
Prior work has examined how recognition errors affect spoken correction. With \textbf{ParleFix}, we find that even when transcripts preserve the same mistake, asking for feedback one turn later can turn a correction into an endorsement. \textbf{VSR} explains why detecting more errors alone can fall short. A tutor can identify a gender error yet leave the article outside the span it proposes to edit.

For Voxtral, full rewrites nearly double sentence repairs but eliminate all 20 exact local matches. A tutor could first rewrite the sentence, then extract and verify a minimal edit that shows the learner what to change.

\textbf{ReEdit} improves repair without increasing false alarms on matched controls, but its reach depends on the edits available. Across 462 faithful Joint trials, Gemini 3.5 Flash repairs 101 Qwen3-Omni misses. As Figure~\ref{fig:scope-panel} shows, Qwen3-Omni flags 64 but has viable candidates for only 25. The other 76 require new candidates. Future tutors could vary the span and supply missing words before ranking edits.

\section*{Limitations}
Scoring one edit at a time against a single reference can miss valid alternatives or edits that work only together. French instructors could assess complete revisions in context and annotate alternative repairs to estimate how often this occurs.

Whether learners apply the feedback later remains open. A classroom study could randomly assign learners to original or revised feedback and test the same constructions in new utterances one week later.
\clearpage
\bibliography{paper_refs}
\onecolumn
\appendix
\addtocontents{toc}{\protect\setcounter{tocdepth}{2}}\renewcommand{\floatpagefraction}{.90}
\setlength{\textfloatsep}{9pt}\setlength{\intextsep}{8pt}
\begingroup
\hypersetup{linkcolor=black}
\begin{center}
{\LARGE\bfseries Appendix\par}
\vspace{1.3em}
{\Large\bfseries Table of Contents\par}
\end{center}
\vspace{1em}
\makeatletter
\renewcommand{\l@section}[2]{\ifnum\value{tocdepth}>0\relax\par\addvspace{10pt}\noindent{\bfseries\def\numberline##1{\makebox[2.2em][l]{##1}}#1\hfill #2}\par\fi}
\renewcommand{\l@subsection}[2]{\ifnum\value{tocdepth}>1\relax\par\addvspace{4pt}\noindent\hspace*{2.2em}\def\numberline##1{\makebox[2.7em][l]{##1}}#1\nobreak\leaders\hbox to .65em{\hss.\hss}\hfill\nobreak\makebox[1.8em][r]{#2}\par\fi}
\@starttoc{toc}
\makeatother
\endgroup
\clearpage
\section{ParleFix Construction and Annotation}
\label{sec:details}
\paragraph{Learner recordings and audio screening.} We use the French subsets of \href{https://doi.org/10.21415/T5G975}{UWI} and \href{https://doi.org/10.21415/T54C7R}{PAROLE} from TalkBank's SLABank \citep{macwhinney-2021-talkbank}. The \href{https://talkbank.org/0share/rules.html}{TalkBank Ground Rules} specify a default \href{https://creativecommons.org/licenses/by-nc-sa/4.0/}{CC BY-NC-SA 4.0} license and require contributor permission for online redistribution of recordings. We quote brief excerpts and direct readers to the original corpora for audio. Of 525 UWI and PAROLE clips, we removed two misaligned recordings. Listeners reviewed 90 clips for which models returned invalid outputs. They retained 43 and excluded 47 for noise, distortion, clipping, overlap or suspected misalignment. This left 240 UWI and 236 PAROLE recordings.

\paragraph{Controlled contrasts.}
We paired 220 errors with corrected controls and added 55 pairs for discourse and register. After addressing \emph{Madame la Pr\'esidente} with \emph{vous}, for instance, the error switches to \emph{Tu peux} and the control keeps \emph{Vous pouvez}. Pronunciation requires a documented realization in learner speech.

\paragraph{Synthesis and verification.} Gemini 3.8 Flash TTS rendered each pair in two voices (Kore and Charon), yielding 550 errors and 550 controls. We matched files to scripts and linked listening judgments by file hash. Across 103 checks (53 pilot, 50 second review), listeners confirmed the intended error in 50 clips and the intended wording in 53 controls. Scripts and designed edits serve as references for all 1,100 clips.

\paragraph{Error types.}
Pronunciation covers sound errors, morphology covers word forms and agreement, syntax covers sentence structure, and lexical semantics covers word choice. Pragmatics and register concern social context, while discourse concerns links across sentences \citep{chollampatt-etal-2019-cross}. For exact repair we normalize case, apostrophes and punctuation. Silent edits receive no credit.

\begin{table}[!htbp]
\centering\scriptsize
\setlength{\tabcolsep}{2pt}\renewcommand{\arraystretch}{1.02}
\begin{tabular*}{\linewidth}{@{\extracolsep{\fill}}lllrr@{}}
\toprule
\textbf{French error type} & \textbf{Learner form in context} & \textbf{Target feedback} & \textbf{Diagnosis} & \textbf{Repair} \\
\midrule
Pronunciation & des bébés (final \emph{s} audible) & Leave the \emph{s} silent & 174 & -- \\
Morphology & Je cherche un chambre. & \textcolor{figblue}{une} & 409 & 287 \\
Syntax & Il refuse partir. & \textcolor{figblue}{de partir} & 305 & 207 \\
Lexical semantics & Ma sœur est acteuse. & \textcolor{figblue}{actrice} & 228 & 129 \\
Pragmatics/register & Madame la Présidente, \ldots\ Tu peux & \textcolor{figblue}{Vous pouvez} & 93 & 60 \\
Discourse & \ldots\ lundi. La veille, mardi, \ldots & \textcolor{figblue}{Le lendemain} & 81 & 61 \\
\midrule
Total & & & 1,290 & 744 \\
\bottomrule
\end{tabular*}
\caption{Diagnostic targets by error type. Of 1,290 diagnostic targets, 744 have a local written repair. Counts pool both sources before repeats. The dash marks pronunciation targets without a written contrast.}
\label{tab:inventory}
\end{table}
\subsection{Reference construction and scoring}\label{sec:reference}\small
Of 740 learner targets, we excluded 174 pronunciation targets and 372 other candidates from written repair, including uncertain reconstructions, stylistic alternatives and completed self-repairs. The remaining 194 edits comprise 94 CHAT annotations and 100 AI proposals. We anchor omissions to adjacent words.

\paragraph{Selecting the local edit.}
For the UWI utterance \emph{et elle peut danser très très bon}, the adverb \emph{bien} modifies \emph{danser}. The reference preserves the repeated intensifier and replaces \emph{très très bon} with \emph{très très bien}. Voxtral supplies exactly this edit twice under Joint and returns no edit under Sequential. The two repeats thus contribute two observations per format and two Joint hits.

\paragraph{Anchoring an omission.}
Gemini 3.5 Flash twice corrects \emph{dizaines années} to \emph{dizaines d'années} under Joint on a PAROLE recording. Sequential offers no edit in either session.
A missing word has no surface span of its own. In the PAROLE example \emph{plusieurs dizaines années}, the annotation marks a missing preposition. We use \emph{dizaines années} as the span and \emph{dizaines d'années} as the reference so that the tutor must show where the preposition belongs.

\paragraph{Handling an incomplete annotation.}
When a replacement was absent, we checked whether a local edit could be specified from the transcript. For example, the learner repeats \emph{chez chez} before \emph{moi}. We collapse the duplicate to \emph{chez}. An isolated fragment such as \emph{c'est le} admits several completions, so we use it for diagnosis alone.

\section{Evaluation Protocol and Additional Results}\label{sec:coverage}
\paragraph{Diagnostic measures.} Following \citet{bryant-etal-2017-automatic}, we score whether the model locates the error (Detection) and whether it also assigns the correct category to that span (Span + Class). Table~\ref{tab:detail} includes targets without a written repair. Table~\ref{tab:main} reports exact repair rates for the eligible subset.

\begin{table}[!htbp]
\centering\scriptsize\setlength{\tabcolsep}{2pt}
\renewcommand{\arraystretch}{1.00}
\begin{tabular*}{\linewidth}{@{\extracolsep{\fill}}llrcc cc@{}}
\toprule
& & & \multicolumn{2}{c}{\textbf{Detection}} & \multicolumn{2}{c}{\textbf{Span + Class}} \\
\cmidrule(lr){4-5}\cmidrule(l){6-7}
\textbf{Model} & \textbf{Error type} & \textbf{Diagnosis} & Seq. & Joint & Seq. & Joint \\
\midrule
\multicolumn{7}{c}{\textbf{Open-Weight Models}} \\
\midrule
Voxtral Small 24B & Pronunciation & 346 & \seqwin{5.8} & 3.2 & 0.3 & \jointwin{0.6} \\
 & Morphology & 812 & 25.2 & \jointwin{25.4} & 9.9 & \jointwin{11.7} \\
 & Syntax & 597 & 30.8 & \jointwin{35.7} & 25.8 & \jointwin{26.1} \\
 & Lexicon & 450 & 16.2 & \jointwin{18.2} & 7.8 & \jointwin{8.0} \\
 & Register & 181 & 22.1 & \jointwin{33.1} & 7.2 & \jointwin{13.8} \\
 & Discourse & 161 & 19.9 & \jointwin{24.8} & 0.6 & \jointwin{1.9} \\
\addlinespace[4pt]
Phi-4 Multimodal & Pronunciation & 326 & \seqwin{12.3} & 9.8 & \seqwin{0.3} & 0.0 \\
 & Morphology & 766 & \seqwin{42.7} & 39.4 & \seqwin{3.0} & 0.5 \\
 & Syntax & 562 & \seqwin{51.2} & 45.9 & \seqwin{48.0} & 44.7 \\
 & Lexicon & 416 & \seqwin{29.6} & 22.8 & 1.0 & 1.0 \\
 & Register & 163 & \seqwin{40.5} & 36.2 & 2.5 & \jointwin{6.7} \\
 & Discourse & 158 & \seqwin{53.2} & 51.9 & 0.0 & 0.0 \\
\addlinespace[4pt]
Qwen3-Omni & Pronunciation & 343 & 5.8 & \jointwin{7.9} & 0.6 & 0.6 \\
 & Morphology & 812 & 36.9 & \jointwin{41.5} & 20.2 & \jointwin{23.8} \\
 & Syntax & 608 & 37.0 & \jointwin{42.1} & 23.0 & \jointwin{28.9} \\
 & Lexicon & 452 & 13.7 & \jointwin{17.7} & 9.3 & \jointwin{11.9} \\
 & Register & 185 & 30.3 & \jointwin{36.2} & 15.1 & \jointwin{24.9} \\
 & Discourse & 161 & 19.3 & \jointwin{47.2} & 2.5 & \jointwin{8.7} \\
\midrule
\multicolumn{7}{c}{\textbf{Closed-Source Models}} \\
\midrule
GPT-Audio-1.5 & Pronunciation & 346 & 3.8 & \jointwin{4.3} & 0.3 & \jointwin{0.6} \\
 & Morphology & 801 & 43.3 & \jointwin{45.6} & 34.0 & \jointwin{36.3} \\
 & Syntax & 591 & 43.0 & \jointwin{48.4} & 29.1 & \jointwin{31.6} \\
 & Lexicon & 442 & 24.7 & \jointwin{25.8} & 15.4 & \jointwin{16.3} \\
 & Register & 172 & 38.4 & \jointwin{42.4} & \seqwin{32.6} & 32.0 \\
 & Discourse & 157 & 42.0 & \jointwin{56.1} & \seqwin{6.4} & 4.5 \\
\addlinespace[4pt]
Gemini-3-Flash & Pronunciation & 348 & \seqwin{6.0} & 2.3 & \seqwin{1.1} & 0.0 \\
 & Morphology & 818 & 44.1 & \jointwin{46.3} & 34.7 & \jointwin{37.7} \\
 & Syntax & 608 & 45.7 & \jointwin{48.5} & 31.4 & \jointwin{34.0} \\
 & Lexicon & 456 & \seqwin{23.0} & 22.8 & \seqwin{15.4} & 13.8 \\
 & Register & 185 & 47.6 & \jointwin{51.4} & 35.7 & \jointwin{37.3} \\
 & Discourse & 162 & \seqwin{63.0} & 54.3 & \seqwin{1.2} & 0.6 \\
\addlinespace[4pt]
Gemini-3.5-Flash & Pronunciation & 342 & 2.0 & \jointwin{2.3} & 0.6 & 0.6 \\
 & Morphology & 813 & 42.6 & \jointwin{43.1} & 31.4 & \jointwin{32.1} \\
 & Syntax & 606 & 43.7 & \jointwin{47.0} & 34.5 & \jointwin{38.3} \\
 & Lexicon & 452 & 17.7 & \jointwin{24.1} & 10.2 & \jointwin{12.6} \\
 & Register & 185 & 48.6 & \jointwin{53.0} & 33.0 & \jointwin{34.1} \\
 & Discourse & 162 & \seqwin{59.3} & 58.0 & 4.9 & \jointwin{9.3} \\
\addlinespace[4pt]
Qwen3.8 Omni Flash & Pronunciation & 343 & \seqwin{9.3} & 7.0 & 1.2 & \jointwin{2.0} \\
 & Morphology & 812 & \seqwin{48.6} & 43.8 & 33.5 & \jointwin{33.9} \\
 & Syntax & 595 & 47.1 & \jointwin{49.6} & \seqwin{27.6} & 26.7 \\
 & Lexicon & 448 & \seqwin{27.9} & 20.3 & \seqwin{14.1} & 9.6 \\
 & Register & 180 & \seqwin{56.1} & 44.4 & \seqwin{31.1} & 28.3 \\
 & Discourse & 162 & \seqwin{61.7} & 58.0 & \seqwin{1.2} & 0.0 \\
\bottomrule
\end{tabular*}

\caption{Error detection and classification by model and error type (\%). Diagnosis counts paired observations, including valid repeats. Both scores use this denominator. Teal and orange mark the higher Sequential and Joint scores, respectively.}

\label{tab:detail}
\end{table}

\newpage
\paragraph{Stability across runs.}
We assessed stability across 14 runs of the four API models. Each run covered all 1,576 recordings with two sessions per format. Table~\ref{tab:main} reports the initial run for GPT-Audio-1.5 and both Gemini models and the first replication for Qwen3.8 Omni Flash.

Joint increased pooled Exact Repair Rate in every run, by 2.59--3.00 percentage points for GPT-Audio-1.5, 5.32--5.85 for Gemini 3 Flash, 2.42--3.50 for Gemini 3.5 Flash and 5.56--6.98 for Qwen3.8 Omni Flash. For the latter, Feedback Stability rose by 4.35--6.80 points, while the change in Transcript Stability ranged from $-1.44$ to $+0.72$ points.

Table~\ref{tab:coverage} gives session coverage and paired counts. For Gemini 3 Flash, two missing pairs leave 1,486 observations from 744 repair targets tested twice. Joint matches 466 reference edits, or 31.4\%.

\begin{table}[!htbp]
\centering\scriptsize\setlength{\tabcolsep}{2pt}

\textbf{A. Session coverage}\par\smallskip

\begin{tabular*}{\textwidth}{@{\extracolsep{\fill}}lrrrrrrrrrr@{}}
\toprule
& \multicolumn{3}{c}{\textbf{Sessions and clips}} & \multicolumn{2}{c}{\textbf{Fidelity}} & \multicolumn{2}{c}{\textbf{Transcript stability}} & \multicolumn{2}{c}{\textbf{Feedback stability}} & \textbf{Repair} \\
\cmidrule(lr){2-4}\cmidrule(lr){5-6}\cmidrule(lr){7-8}\cmidrule(lr){9-10}\cmidrule(l){11-11}
\textbf{Model} & Valid & Missing & Complete & Pairs & Words & Seq. & Joint & Seq. & Joint & Errors \\
\midrule
\multicolumn{11}{c}{\textbf{Open-Weight Models}} \\
\midrule
Voxtral Small 24B & 6272 & 32 & 1544 & 3142 & 27058 & 1571 & 1571 & 1549 & 1571 & 1473 \\
Phi-4 Multimodal & 6076 & 228 & 1380 & 2987 & 25439 & 1564 & 1431 & 1509 & 1431 & 1399 \\
Qwen3-Omni & 6291 & 13 & 1564 & 3148 & 27095 & 1576 & 1572 & 1568 & 1572 & 1481 \\
\midrule
\multicolumn{11}{c}{\textbf{Closed-Source Models}} \\
\midrule
GPT-Audio-1.5 & 6226 & 78 & 1533 & 3076 & 26761 & 1572 & 1537 & 1571 & 1537 & 1467 \\
Gemini-3-Flash & 6301 & 3 & 1573 & 3150 & 27120 & 1575 & 1575 & 1574 & 1575 & 1486 \\
Gemini-3.5-Flash & 6297 & 7 & 1571 & 3145 & 26996 & 1574 & 1573 & 1574 & 1573 & 1486 \\
Qwen3.8 Omni Flash & 6273 & 31 & 1548 & 3139 & 27028 & 1576 & 1564 & 1560 & 1564 & 1462 \\
\bottomrule
\end{tabular*}

\medskip\textbf{B. Paired outcomes}\par\smallskip

\begin{tabular*}{\linewidth}{@{\extracolsep{\fill}}l*{11}{r}@{}}
\toprule
& \multicolumn{5}{c}{\textbf{Error diagnosis}} & \multicolumn{3}{c}{\textbf{Exact repairs}} & \multicolumn{3}{c}{\textbf{Controls accepted}} \\
\cmidrule(lr){2-6}\cmidrule(lr){7-9}\cmidrule(l){10-12}
& & \multicolumn{2}{c}{Located} & \multicolumn{2}{c}{Span + Class} & & & & & & \\
\cmidrule(lr){3-4}\cmidrule(lr){5-6}
\textbf{Model} & Total & Seq. & Joint & Seq. & Joint & Total & Seq. & Joint & Total & Seq. & Joint \\
\midrule
\multicolumn{12}{c}{\textbf{Open-Weight Models}} \\
\midrule
Voxtral Small 24B & 2547 & 554 & 612 & 284 & 317 & 1473 & 140 & 207 & 1099 & 1082 & 1043 \\
Phi-4 Multimodal & 2391 & 928 & 828 & 302 & 270 & 1399 & 2 & 16 & 1036 & 158 & 124 \\
Qwen3-Omni & 2561 & 694 & 843 & 380 & 485 & 1481 & 131 & 185 & 1100 & 1075 & 1008 \\
\midrule
\multicolumn{12}{c}{\textbf{Closed-Source Models}} \\
\midrule
GPT-Audio-1.5 & 2509 & 855 & 941 & 579 & 614 & 1467 & 209 & 253 & 1096 & 1043 & 989 \\
Gemini-3-Flash & 2577 & 955 & 969 & 617 & 648 & 1486 & 379 & 466 & 1100 & 1038 & 1095 \\
Gemini-3.5-Flash & 2560 & 884 & 944 & 581 & 630 & 1486 & 513 & 563 & 1098 & 1091 & 1092 \\
Qwen3.8 Omni Flash & 2540 & 1033 & 940 & 561 & 535 & 1462 & 224 & 310 & 1098 & 1046 & 1068 \\
\bottomrule
\end{tabular*}

\caption{Evaluation coverage and raw outcomes. Of 6,304 sessions per model, Phi-4 has the most missing sessions. Complete recordings have four valid diagnoses. Pairs and Words give paired transcription counts and reference words. Stability requires two valid outputs per format. The Errors column counts paired repair targets. Each Total applies to both formats. We count only explicit acceptances of controls.}
\label{tab:coverage}
\end{table}

\begin{table}[!htbp]
\centering\small
\begin{tabular}{@{}lrrrrrrr@{}}
\toprule
& & \multicolumn{2}{c}{Agreements} & \multicolumn{4}{c}{Change in recordings (Joint $-$ Seq.)} \\
\cmidrule(lr){3-4}\cmidrule(l){5-8}
Model & $N$ & Seq. & Joint & Misses & Repairs & Other & Total \\
\midrule
Qwen3-Omni & 548 & 399 & 336 & $-98$ & $+29$ & $+6$ & $-63$ \\
Voxtral & 541 & 324 & 277 & $-83$ & $+16$ & $+20$ & $-47$ \\
Phi-4 & 506 & 164 & 141 & 0 & $-23$ & 0 & $-23$ \\
\bottomrule
\end{tabular}
\caption{Feedback agreement on controlled error recordings. Each recording with four valid diagnoses counts once per model. Misses, Repairs and Other give $\Delta M$, $\Delta C$ and $\Delta O$ in Equation~\ref{eq:agreement}. Total gives the net change in the number of recordings with identical feedback.}
\label{tab:agreement}
\end{table}

\newpage
\section{Decomposing Correction Failures}
\label{sec:scopeaudit}
\paragraph{Why a replacement must fit its span.}
For \emph{Ce bruit me rendre fou}, Qwen3-Omni replaces \emph{me rendre} with \emph{me rend fou}, repeating \emph{fou}. Quoting the full transcript elicits \emph{Ce bruit me rend fou}.

\paragraph{Variation across sources and error types.}
For lexical errors, four models favor Joint and two favor Sequential, with Phi-4 tied at zero. Gemini 3.5 Flash gains 7.0 points while Qwen3.8 Omni Flash loses 6.3. Five models favor Joint on discourse errors and two favor Sequential.

For Qwen3-Omni, Joint raises feedback stability by 7.14 points on UWI and 2.66 on PAROLE but lowers it by 8.55 on synthetic speech. For discourse, transcript stability falls by 1.25 points and feedback stability falls from 70.89\% to 37.50\%. Sequential repeats its feedback on 46 of 54 synthetic discourse errors, accepting 40 twice. Of these 40, 29 elicit inconsistent feedback under Joint and none yield two identical exact repairs. Joint repeats 21 responses, including nine misses. In morphology, repeated exact repairs rise from 12 to 20.

\paragraph{Samples and units.}
There are 550 controlled error recordings per model and two repeats per format. Of 3,850 model--recording combinations, 3,771 have all four valid diagnoses. Within each model we count agreements over these recordings. For repair we pair responses by recording and repeat index, yielding 7,542 comparisons. A repeat index aligns observations, not random numbers across models. For the stricter analysis, the transcripts from both formats of Qwen3-Omni and Voxtral must all match the erroneous script. Requiring only identical transcripts containing the annotated error span yields 462 comparisons. An insertion may already have been corrected while its anchor word remains. Requiring the whole script leaves 423. This selection is independent of whether the model flags or repairs the error, but conditions on generated text.

\paragraph{Verdict switches.}
On the 423 shared trials, verdict gains and losses are 37 and one for Qwen3-Omni and 19 and seven for Voxtral.

\paragraph{Accounting identity.}
Let $V$ count successful Joint repairs of errors explicitly accepted by Sequential minus successful Sequential repairs of errors explicitly accepted by Joint. Among trials with two error verdicts, let $U_f$ count responses without a usable quote in format $f$, and $W_f$ count failed responses with a usable quote. For these panels, transitions involving uncertainty contribute zero net repairs. The difference in sentence repair counts is therefore
\[
R_{\mathrm{J}}-R_{\mathrm{S}}= V-(U_{\mathrm{J}}-U_{\mathrm{S}})-(W_{\mathrm{J}}-W_{\mathrm{S}}).
\]
For Qwen3-Omni this gives $36-6+5=35$. For Voxtral, $12-24+14=2$. In the additional Voxtral run, $15-20+1=-4$. The identities describe transitions in observed answers. They do not assign causal effects to the three terms.

\begin{table}[!htbp]
\centering\small
\begin{tabular*}{.98\linewidth}{@{\extracolsep{\fill}}llrrrrrr@{}}
\toprule
& & &\multicolumn{4}{c}{\textbf{Single-field revisions}} & \\
\cmidrule(lr){4-7}
Model & Failed format & Losses & Quote only & Text only & Either & Neither & Families\\
\midrule
Qwen3-Omni & Sequential & 9 & 0 & 5 & 1 & 3 & 9\\
& Joint & 10 & 2 & 3 & 1 & 4 & 7\\
Voxtral & Sequential & 22 & 2 & 15 & 1 & 4 & 14\\
& Joint & 32 & 3 & 5 & 2 & 22 & 16\\
\midrule
Voxtral, new draws & Sequential & 10 & 0 & 6 & 0 & 4 & 7\\
& Joint & 29 & 4 & 7 & 0 & 18 & 16\\
\bottomrule
\end{tabular*}
\caption{Span and replacement failures. For Voxtral under Joint, 22 of 32 failed repairs require changes to both the span and replacement. Both formats report an error and exactly one repairs the sentence. Each row partitions the failures of the named format. Either means that changing either field alone could succeed. Neither means that no individual suggestion admits a successful one-field change. Text is the proposed replacement.}
\label{tab:crossfields}
\end{table}

\paragraph{Single-field bounds.}
Table~\ref{tab:crossfields} uses normalized words. For a fixed quoted span, we check that the unedited prefix and suffix agree with the target and do not overlap there. For a fixed replacement $c$, the only possible length of a source span is $|x|+|c|-|y|$. We test every nonempty, uniquely occurring contiguous span of that length. We check all suggestions, one edit at a time. A trial is credited at most once in each search. The reference is available to this diagnostic, never to an intervention policy. Restricting the search to the actual quotes of the successful format recovers two of 32 Voxtral Joint losses and two of 22 Sequential losses.

\paragraph{Robustness of the scope comparison.}
Of 254 Voxtral trials with two error verdicts, 30 lose every usable span under Joint and six gain one. The rate of unusable spans rises by 9.45 percentage points, with a 95\% interval of $[4.89,14.40]$. Of 40 and 64 failures without a usable span, respectively, three per format lack a locatable quote. The remaining 37 and 61 offer a uniquely locatable span that cannot cover the required change. Among the same 223 trials where both models flag the error in both formats, failures without usable spans increase from 32 to 50 for Voxtral and from four to nine for Qwen3-Omni. Excluding morphology, they still rise from seven to 20 on 148 Voxtral trials, but both formats now repair 112 sentences.

\paragraph{New draws.}
We reuse the first Sequential turn and draw new continuations on 487 error recordings and their controls outside the initial Voxtral panel. Of 974 error trials, 934 Sequential and 959 Joint responses are valid. Requiring two valid responses and two transcripts matching the error script leaves 392 trials (239 recordings, 40 families). Of 259 with two error verdicts, 25 lose a usable span and five gain one. The increase is 7.72 percentage points, with a 95\% interval of $[2.63,13.17]$. The 54 Joint failures without a usable span include 50 with a uniquely located but insufficient span, three with no match and one ambiguous match. These analyses were developed after inspecting the quotation interventions. The two panels overlap in recordings.

\section{Causal Interventions on Error Verdicts}
\label{sec:voxdesign}\label{sec:intervention}
\subsection{Attention exchange and verdict alignment}
\paragraph{Generation and alignment.}
We use the unquantized Qwen3-Omni Thinker and Voxtral-Small-24B-2507 in BF16 with Transformers 4.57.3 and PyTorch 2.8.0. We preserve the original audio, the full Sequential first turn and the actual prefix through the opening of the verdict. We align the last query predicting the verdict by field boundary, not absolute sequence index. Layer indices start at zero. For a component exchange we replace its output at this query only. Earlier cached keys and values and the recipient's position remain unchanged. We continue generation with matched random draws within each comparison, temperature 0.6, nucleus probability 0.95 and a 900-token limit. For the verdict-only control we fix the first token of \emph{error} without replacing any state. An uncertain or invalid verdict does not count as explicit acceptance.

\paragraph{Choice of Qwen layers.}
An exploratory decomposition of residual updates along the final verdict direction ranked attention at layer 43 first in absolute contribution to the between-format difference in error versus control separation. We selected layers 42--43 using this decomposition and previous single-layer results. These data informed selection and do not constitute an independent test. In the 18 recurrent cases below, exchanging only the queries in these two layers or adding two logits to the error token each recovers eight repairs, compared with 11 for exchanging attention outputs.

\paragraph{Historical selection.}
The initial cases require matching transcripts retaining the annotated error, Sequential acceptance and successful Joint repair. We recheck these criteria on new draws. The 26 Qwen3-Omni and 23 Voxtral opportunities are historical selections, not all possible successes. The Voxtral trials come from 21 recordings. With a second draw and the original first turn, five recur, including three from the first draw. Regenerating the first turn yields six recurrences with one invalid diagnosis retained in the denominator. None of these repeats adds a new recording. In a separate reconstruction of the first six recurrences, the error token remained in the nucleus under the two-layer exchange, but none of the original draws selected it. Four logit margins matched exactly and two differed by 0.125. On 28 common recordings with two repeats, the Qwen exchange raises repairs from 20 to 22 but false alarms from one to four.

\paragraph{Attention transfer.}
We transfer pre-verdict attention outputs from Joint to Sequential on the same recording. Qwen3-Omni layers 42--43 recover 11 of 18 recurrent cases. On 56 trials the transfer adds two repairs and three false alarms. Voxtral layers 28--29 increase the error margin in all six recurrences without changing a verdict.

\paragraph{Selection in Voxtral.}
We initially rank adjacent attention layers by their signed contribution to the format difference in error versus control margins, read through final normalization and the output projection. This selects layers 28--29. We then switch to actual forward interventions. We use 64 recordings across 32 families for discovery, 68 in 17 other families for internal verification and 355 more from the same 49 families for sensitivity. The unit is a recording and its matched control, each repeated twice. We test eight disjoint windows of five layers per component type, compare constituent layers and adjacent pairs in discovery, and retain one attention window $S$ and one feed-forward window $T$. We also test residual states as a comparison. The verification results play no role in choosing these windows.

\paragraph{Directional contrast.}
Let $m$ be the logit of the first error token minus that of acceptance, and let $\delta_f$ be the change in $m$ when format $f$ receives a patch from the other format. We compute $d_f=\delta_f(\mathrm{error})-\delta_f(\mathrm{control})$ on each matched pair and score $(d_{\mathrm{Seq}}-d_{\mathrm{Joint}})/2$. We weight families equally when screening. Replaying the unaltered query and copying the original state back serve as numerical checks. The four main interventions use the same input and the same decision position.

\begin{table}[!htbp]
\centering\small
\begin{tabular*}{.98\linewidth}{@{\extracolsep{\fill}}lrr@{}}
\toprule
Intervention & Verification, $n=136$ & Additional, $n=710$\\
\midrule
Exchange attention $S$ (15--19) & 0.535 [0.329, 0.750] & 0.455 [0.352, 0.557]\\
Exchange $S$, restore recipient $T$ & 0.201 [0.137, 0.275] & 0.158 [0.121, 0.196]\\
Write only the $T$ outputs induced by $S$ & 0.341 [0.193, 0.496] & 0.303 [0.232, 0.377]\\
Exchange feed-forward $T$ (35--39) & 0.869 [0.424, 1.322] & 0.881 [0.685, 1.077]\\
\bottomrule
\end{tabular*}
\caption{Effects of attention exchange on verdicts. Restoring recipient feed-forward outputs reduces the effect of the attention exchange in both samples. Bidirectional shifts in error versus control separation, in logit units. Intervals resample sentence families with both repeats and matched controls kept together. The two panels use different recordings.}
\label{tab:component}
\end{table}

\paragraph{Specificity.}
Restoring $T$ attenuates the effect of $S$ by 0.334 [0.190, 0.486]. This exceeds attenuation under four norm-matched signed permutations by 0.295 [0.155, 0.440] on average and under the neighboring window by 0.263 [0.153, 0.378]. This tests component dependence, leaving other paths open. On the additional recordings, removing direct access to the transcript at the donor's final query in $S$ reduces the contrast by only 0.067 [0.048, 0.088] relative to masking as many instruction tokens. Earlier states still encode the transcript.

\paragraph{Free continuations.}
Of 392 strict Voxtral trials, 122 were initially accepted by Sequential. In a matched replay batch, 120 remain misses (79 recordings, 21 families). The original two-layer patch recovers one and $T$ recovers six, five of 92 in discovery families and one of 28 in verification families. Forcing the verdict recovers 34. Among the 18 reports newly triggered by $T$, three first spans cannot support the target and nine reports fail despite an eligible span. Compared with fixing only the verdict, 14 of 18 entire sampled sequences match. This comparison conditions on a switch. It cannot prove that a correct edit existed before the decision.

\subsection{Revisiting Sequential acceptances in Qwen3-Omni}\label{sec:preview}

\paragraph{Decision rule.}
For each audio input, we retain the original Sequential answer unless its first decision token indicates acceptance and the patched answer starts with an error verdict. We exchange attention outputs at layers 42--43 from the Joint prefix on the same audio. A separate Sequential branch fixes the verdict to \emph{error}. While the first replacement is still copying the quoted tokens, we compare the next copy token's logit with the best alternative before sampling. We allow the switch as soon as the alternative strictly wins. If the draw deviates before this condition holds, the readout is unavailable, or copying completes, the original answer stands. When the check passes we select the complete patched answer. We never splice suggestions. Neither the reference, the control recording, the Joint verdict nor the other repeat enters the selection. All branches were generated in full for auditing. The procedure requires additional forward passes.

\paragraph{Evaluation.}
Runs 1 and 2 use different sampling streams (730 and 731) on the same 122 recording pairs in 11 families outside development of the copy check. Run 3 (732) uses 122 other pairs from 14 families seen in previous development. We regenerate the first transcript in each run. The original speech and full history accompany each second turn. These families were involved in earlier experiments. We do not treat them as unseen corpora or pool the three runs. We check unchanged hooks and same-source writeback in the same batch. No baseline or primary intervention response was invalid.

\begin{table}[!htbp]
\centering\small

\begin{tabular*}{\linewidth}{@{\extracolsep{\fill}}lrrrrrr@{}}
\toprule
Policy & Repaired & Exact & Alarms & Twice & Stable repair & Agreement\\
\midrule

Original & 97/96/68 & 8/11/18 & 6/7/6 & 42/42/29 & 32/33/25 & 92/93/93 \\
Exchange & 106/101/79 & 8/11/22 & 11/14/16 & 47/45/34 & 34/35/28 & 82/84/74 \\
Exchange + check & 106/101/78 & 8/11/21 & 8/10/9 & 47/45/34 & 34/35/28 & 85/87/83 \\
Bias + check & 103/99/75 & 8/11/21 & 7/8/8 & 46/44/33 & 34/35/28 & 92/93/94 \\
\bottomrule
\end{tabular*}

\caption{Qwen3-Omni on matched errors and controls. Each cell lists runs 1/2/3 separately. The copying check reduces false alarms at a cost of at most one repair per run. The first three metrics count trials out of 244. The last three count recordings out of 122. Bias adds two logits to the error token. Twice requires two repairs, stable repair also requires identical feedback, and agreement includes repeated failures.}

\label{tab:previewfull}
\end{table}

\paragraph{Repairs, costs and recurrence.}
The intervention with the check in Table~\ref{tab:previewfull} improves repair by 3.69 [0.00, 8.19], 2.05 [0.00, 4.46] and 4.10 [1.19, 7.35] percentage points. The false-alarm changes in percentage points are 0.82 [0.00, 2.02], 1.23 [0.00, 2.50] and 1.23 [0.00, 2.54]. Preserving original successes follows from leaving all existing reports intact. Of 38, 39 and 65 original misses with faithful transcripts in both formats, exchange without the check triggers 15, 14 and 19 reports and recovers seven, five and five repairs. The check retains those recoveries. Among the 35 strict misses shared by the first two runs, only two are recovered in both. The three extra repairs over bias in Run 3 all fall outside the strict subset.

\paragraph{Agreement on error categories.} Requiring the correct category as well as stable repair changes counts from 24 to 25, 24 to 25 and 21 to 21. The two additional stable repairs in runs 1 and 2 involve the same recordings. The fixed bias also adds the missing article in \emph{On visite Château du Village} and incorrectly changes \emph{préfète} to \emph{préfet} on a correct control.

\paragraph{Repeated misses.} Repeated acceptances of an error decline by nine, nine and 17. Of those, six, seven and ten become disagreements in which neither response repairs the sentence. Even a reduction in repeated misses can therefore coexist with more inconsistent unsuccessful feedback.

\subsection{Verdict steering in Qwen3-Omni}

\begin{table}[!htbp]
\centering\small
\setlength{\tabcolsep}{3pt}
\begin{tabular*}{\linewidth}{@{\extracolsep{\fill}}lrrrrr@{}}
\toprule
&\multicolumn{3}{c}{\textbf{Error responses (468)}}&\multicolumn{2}{c}{\textbf{Recording--format pairs (234)}}\\
\cmidrule(lr){2-4}\cmidrule(l){5-6}
\textbf{Intervention} & Flagged & Exact edit & Sentence repaired & Stable feedback & Control flagged\\
\midrule
Same-batch control & 282 & 58 & 203 & 159 & 16\\
SAE, smaller step & 285 & 58 & 201 & 154 & 16\\
SAE, larger step & 300 & 58 & 202 & 144 & 22\\
Linear direction & 301 & 58 & 202 & 142 & 22\\
Random direction & 286 & 58 & 203 & 156 & 16\\
\bottomrule
\end{tabular*}
\caption{Verdict steering in Qwen3-Omni. The larger sparse autoencoder (SAE) step elicits 18 more error reports than the control but one fewer sentence repair. Each of 117 complete pairs contributes two formats and two repeats. Stable feedback requires agreement across repeats on the error version. A control counts if flagged at least once.}
\label{tab:steer}
\end{table}
If greater willingness to flag errors drives the repair gain, increasing that willingness directly should improve repair. For this steering experiment, we develop interventions on 38 script families (428 script--voice pairs) and test them on the remaining 11 (122 pairs).
\paragraph{Activation patching.}

Following the activation patching approach of \citet{conmy2023circuit}, we exchange internal states between formats. On 122 held-out pairs, swapping layer 38 states between formats in both directions just before the verdict shifts the score for flagging over accepting toward Joint by 1.22 logits (95\% interval 0.55 to 1.99). With the verdict, target words and error type fixed, the mean change in the reference repair's log probability is $+0.001$ (interval $-0.006$ to $0.007$).

\paragraph{Intervention timing.}
The intervention depends on the patched position and generated prefix. To avoid cancellation, we compare absolute changes in repair log probability. Swapping states just before the replacement increases the mean absolute change from 0.021 at the verdict to 0.274 (difference 0.253, 95\% interval 0.090 to 0.437). The repair score is more sensitive just before the edit than at the verdict.

\paragraph{Steering during generation.}
During free generation of verdicts and edits, we use SAE steering \citep{laptev2025flow,cho2026corrsteer} with an SAE trained on the development set to adjust the layer 38 state just before the verdict. All branches share the same prefix and random stream within each comparison.

With the larger adjustment in Table~\ref{tab:steer}, flags rise from 282 to 300 while sentence repairs fall from 203 to 202. Of 22 newly flagged responses, 12 locate the target and three repair it. Four earlier successes become acceptances, all on one script. False alarms also rise from 16 to 22 controls. The linear intervention gives similar results. These interventions increase flagging without reproducing the repair gain.
\subsection{Implementation of the steering controls}
\paragraph{Patch positions.}
We exchange the residual stream between formats at layer index 38 with the transcript fixed. We patch one position at a time, either immediately before the verdict or immediately before the replacement. Both conditions use the same reference verdict, span and class to score the repair.

\paragraph{Free generation.}

We use Qwen3-Omni-30B-A3B-Instruct with temperature 0.6, top-$p$ 0.95 and a 900-token limit. We compare the original instruction and two revisions on one pair per development family, prioritizing false alarms before repair and stability. Appendix~\ref{sec:prompt} gives the selected checklist. Sequential retains the original first turn across interventions. We read the residual stream at the opening quote of the verdict field. No reference or control is supplied during free generation.

\paragraph{Training.}
We train a 4,096-feature Top-$k$ SAE ($k=32$) for 32 epochs on 34,240 positions from 38 families, including the end of the transcript and positions preceding diagnostic fields. We standardize activations by position. The verdict direction is a unit-length decoder-weighted sum over the 16 largest absolute differences in mean code between error and control recordings. We use seed 721 for generation. A pilot with a simpler trigger yielded 194 sentence repairs without steering and 195 with steering out of 460 error responses.

\paragraph{Trigger and controls.}
Using 910 development states, we center sparse codes by prompt and stage and normalize to unit length. Two ridge readouts (penalty 2) predict $2g-1$ and $y-g$, where $g$ indicates a generated error verdict and $y$ the designed error label. For predictions $p,d$, we increase the verdict signal when $p<0$ and $p+2d>0.2$, decrease it when $0<p<0.4$ and $p+2d<0.4$, and otherwise leave it unchanged. We selected thresholds on development predictions grouped by family. The large step uses 0.55 times the training root mean square norm, and the smaller step uses 0.22 for increases and 0.34 for decreases. Linear and random controls use the larger step.

The trigger selects 89 of 976 generations, including 83 increases. All five branches share the same recomputation batch, pre-intervention state and random stream. We reuse the remaining 887 outputs. Rebatching changes the action that the readouts would choose on 29 selected generations, so we compare only against the matched recomputation. Restricting further to 95 pairs with unchanged prefixes and actions preserves the rise in flags (243 to 253 of 380) and leaves exact hits at 49.

\section{Span Selection and Replacement Generation}
\label{sec:window}
\paragraph{Effects of span choice on the generated edit.}
We use the original 122 Voxtral misses from 81 recordings in 22 families, including two that did not recur in the later replay. We fix the first verdict token to \emph{error}, retain the real prefix up to the first quotation and insert the model's own quote or its whole first-turn transcript. We use two matched suffix draws. Widening a quotation changes both its content and length. Equal retry counts can therefore entail different token costs. One missing quote counts as two failures in every arm. When the model can change the category, repairs rise from 56 to 111 out of 244. Providing the annotated span instead yields 55 sentence repairs but 78 local matches. These measures impose different constraints on the proposed edit.

In the follow-up we fix the first category to the model's own prediction from the original forced report and sample from the first replacement token. Switching to the complete transcript yields 61 gains and ten losses, a difference of 20.90 points [7.67, 37.62]. Only 62 opportunities have a shorter original span that can already support the target. On these the gain is 26 of 124 continuations. Scope affects the replacement even when it does not rule out a correct answer. Since the intervention changes both the quoted content and its length, we cannot isolate their contributions.

\paragraph{Attention masks.}
In a first experiment, masking access to the quotation only from the first correction prediction onward leaves most of the scope advantage intact. We therefore specified an additional timing contrast before collecting the next batch. At all 40 layers we mask attention to the words inside the first quote. The early window begins when processing the first separator after the quote and stops before the query that predicts the first replacement token. The late window includes that query and all subsequent ones. The two-window mask is their union. The control masks the same number of instruction tokens separately for each span. The audio, first transcript and earlier cached states remain available. Unmodified duplicates match within the batch. We compare within batch because the number of original-span repairs without masking changes from 59 to 57 across batches.

\begin{table}[!htbp]
\centering\small
\begin{tabular*}{.96\linewidth}{@{\extracolsep{\fill}}lrrr@{}}
\toprule
Window & Mask instruction & Mask quotation & Difference in gains\\
\midrule
Early & $58\to112$ & $51\to104$ & $-1$\\
Late & $59\to111$ & $53\to104$ & $-1$\\
Both & $58\to111$ & $19\to59$ & $-13$\\
\bottomrule
\end{tabular*}
\caption{Voxtral repairs under quotation masking. Full quotations improve repair in every condition, with the smallest gain when both quotation windows are masked. Successful Voxtral continuations out of 244 under the original and full quotation, respectively. The last column subtracts the instruction-control gain from the quotation-mask gain. The unmasked baseline in this batch is $57\to110$, compared with $59\to110$ in the preceding batch.}
\label{tab:masks}
\end{table}

\paragraph{Prespecified contrast within the follow-up.}
In Table~\ref{tab:masks}, adding the early block to the late block changes the relative advantage by $-13-(-1)=-12$ successes. This corresponds to $-4.92$ percentage points, with a 95\% interval of $[-14.83,3.55]$. This becomes $-10$ on 219 continuations valid across all 14 relevant conditions, $+2$ on the 124 with a feasible short span and zero on the 58 from earlier verification families. Thus the scope advantage does not reliably disappear when we block access to the quote.

\paragraph{What the model wrote.}
For the first suggestion only, we apply its replacement to each candidate quotation without regenerating it. Under the combined quote mask, 61 of 244 original-span replacements work under at least one scope. Only 17 work with their actual quote. In all 44 mismatches the model supplies the entire target sentence as the replacement for a shorter fragment. For example, replacing \emph{Château du Village} in \emph{On visite Château du Village} with \emph{On visite le Château du Village} duplicates \emph{On visite}. Of 40 first-suggestion successes lost relative to the instruction mask, 16 have this mismatch. The other 28 mismatches were already failures on the first suggestion under that control. We found no such full-target substitution for a uniquely located partial quote in Voxtral's first suggestions on the original 423 paired trials.

\paragraph{Post hoc comparison of identical replacement text.}
Sixteen opportunities already quote the full transcript and 105 have distinct spans. Of 210 continuations for distinct spans, 187 are valid for both scopes without masking and with each of the six masks. They represent 71 recordings in 22 families. The increase in identical replacements across scopes with both windows blocked is 59.36 points [48.60, 67.53]. It occurs in both draws (56/91 and 56/96). This diagnostic selects on output validity and does not measure feedback stability across repeats. In the full sample, identical replacement text occurs in 153/235 jointly valid continuations under the combined quotation mask versus 33/233 under the matched instruction mask.

\section{Edit Verification and Prompt Baselines}

\label{sec:hearing}
Motivated by work on audio hallucinations and self-verification \citep{zhao2026halluaudio,hong2024closer}, we tested whether a tutor can screen its proposals after generation. Form--Necessity Verification (FNV) asks about the spoken form and the need for the edit separately. This complementary experiment scores existing candidates without patching or steering the model.
\begin{figure}[!htbp]
\centering
\begin{tikzpicture}[font=\sffamily\small,text=figink]
\foreach \x/\titletext in {0/Error recording,5.15/Correct control,10.3/Pair success}{
\begin{scope}[xshift=\x cm]
\node[font=\sffamily\bfseries\small] at (1.65,1.02) {\titletext};
\foreach \v in {0,275,550}{
\draw[figline] (\v*.006,0.73)--(\v*.006,-.65);
\node[font=\sffamily\scriptsize,text=figmuted] at (\v*.006,-.90) {\v};}
\end{scope}}
\foreach \x/\a/\b in {0/352/255,5.15/204/3,10.3/176/255}{
\fill[figorange!85] (\x,.12) rectangle (\x+\a*.006,.54);
\fill[figteal!85] (\x,-.52) rectangle (\x+\b*.006,-.10);
\node[anchor=west] at (\x+\a*.006,.33) {\a};
\node[anchor=west] at (\x+\b*.006,-.31) {\b};}
\fill[figorange!85] (2.45,-1.60) rectangle (2.82,-1.31);
\node[anchor=west] at (2.9,-1.45) {Direct recommendation};
\fill[figteal!85] (7.5,-1.60) rectangle (7.87,-1.31);
\node[anchor=west] at (7.95,-1.45) {Form and necessity checks};
\end{tikzpicture}
\caption{Qwen3-Omni verification of supplied edits. Qwen3-Omni evaluates a supplied edit on 550 matched pairs. The first two panels count recommendations. The third counts pairs on which the model recommends the change only for the error recording. Separate checks prevent many unnecessary recommendations but also suppress some warranted ones.}
\label{fig:checks}
\end{figure}
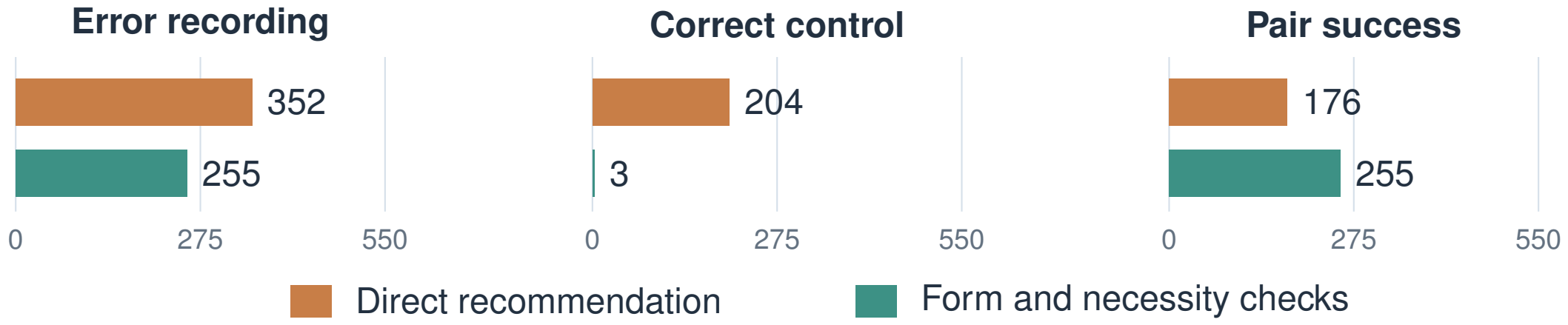

\subsection{Verification of Supplied Edits}

For \emph{Les enfants va au parc}, the proposed change from \emph{va} to \emph{vont} restores agreement. For \emph{Les enfants vont au parc}, it corrects a mistake the learner never made. With the Kore voice, Qwen3-Omni selects the spoken form correctly on each recording when offered the two alternatives. Asked directly whether to recommend the edit, it endorses the change on both recordings in both option orders.

\paragraph{Form and necessity.}
\emph{Form} asks which alternative was spoken. \emph{Necessity} assumes the quoted words occurred and asks if the edit is needed. \emph{Direct recommendation} explicitly requires both conditions. For 550 pairs, two recordings, two edit directions and two option orders give 13,200 scores across three questions. We require a positive mean logit margin across orders.

\paragraph{Advice on correct speech.}
Qwen3-Omni identifies both spoken forms on 443 pairs. Direct advice succeeds on 176 pairs, where it recommends the edit for the error and withholds it for the control. On 203 of the 204 controls that receive unwarranted advice, the model picks the correct spoken form when asked separately. The state swaps in Table~\ref{tab:patch} reveal sensitivity to the recording.

Figure~\ref{fig:checks} shows that requiring both checks to pass raises pair success from 176 to 255, a gain of 14.36 points (interval 4.75 to 24.18). An oracle threshold maximizing pair success on the same direct scores achieves 177. The checks reduce false recommendations from 204 to three but also reduce warranted ones from 352 to 255. The trade-off varies by construction. Pair success rises from 33 to 81 of 170 for morphology and falls from 80 to 72 of 170 for syntax.

\subsection{Representation of the spoken form}

With the proposed edit fixed, we swap answer states between recordings. Table~\ref{tab:patch} shows that SAE reconstructions preserve most of the shift toward the donor across all three tasks.

\begin{table}[!htbp]
\centering\small
\begin{tabular*}{.96\linewidth}{@{\extracolsep{\fill}}lrrrr@{}}
\toprule
\textbf{Task} & \textbf{Full state} & \textbf{SAE reconstruction} & \textbf{Residual} & \textbf{Permutation}\\
\midrule
Form & 4.73 [3.75, 5.72] & 4.17 [3.29, 5.17] & 0.23 & 0.02\\
Necessity & 4.35 [3.39, 5.14] & 4.15 [3.20, 4.93] & 0.16 & $-0.17$\\
Recommendation & 4.10 [3.19, 4.87] & 4.02 [3.21, 4.73] & 0.06 & $-0.09$\\
\bottomrule
\end{tabular*}
\caption{Full-state and SAE interventions. SAE reconstructions retain most of the full-state shift on all three tasks. Mean bidirectional logit shifts on 36 held-out pairs. Brackets give family bootstrap intervals. Each intervention is evaluated separately.}
\label{tab:patch}
\end{table}

\paragraph{Answer-position patches.}
Of 274 eligible pairs we sample 144 across families and evaluate 36 held-out pairs from nine families. We average shifts in the option score toward the donor across both directions and option orders at layer index 38. We choose one previously successful proposal per eligible pair by hash, cover available families first and fill the remaining slots by hash. A separate verification SAE trains on 7,440 development positions. For source state $h$ and donor $h'$, the reconstruction intervention adds $R(h')-R(h)$ to $h$, with $R$ the SAE reconstruction. The residual intervention replaces $R$ with $I-R$. Replaying the same input yields zero shift.

\paragraph{Direct recommendation prompt.}
The instruction accompanying the edit and recording includes the following two sentences. \emph{Recommend only if the learner actually said the quoted words, the error is clear, and the proposed change fixes it. Reject a merely stylistic change.}

\paragraph{Robustness of the supplied-edit task.}
Requiring success separately in both option orders gives 117 pairs for direct recommendation and 193 for the two checks. Requiring the reverse edit to be rejected on both recordings in addition to forward pair success gives 165 and 252 pairs, respectively. On the 122 pairs held out for intervention training, forward success rises from 48 to 69 (95\% interval for the difference $-1.54$ to 38.53 points). Combining direct recommendation with form identification alone succeeds on 279 of 550 pairs and recommends a change on one control. This result motivates testing form identification as a first step in screening feedback.

\subsection{Selection of Generated Edits}

\paragraph{Where selection occurs.}
We give Qwen3-Omni the recording and each edit from either format. A fixed rule selects feedback after generation, with unchanged weights and no activation steering.

We first require both checks to endorse every generated edit. On 548 complete Qwen3-Omni pairs, this rule reduces false alarms from 62 to 23 controls. Sentence repairs fall from 471 to 445, and the rule defers 245 of 2,192 responses for review.

The FNV rule (\emph{Both}) keeps uniquely located Joint edits unless both checks reject them. If none survive, we prefer a uniquely located Sequential edit that passes both checks. Otherwise we use an explicit acceptance if available or the original Joint response. The Locate baseline uses the same fallback order without verification.

\paragraph{Example of a veto.}
In the second Joint response to the Charon recording of \emph{Elle peint souvent en plein air} (she often paints outdoors), the tutor transcribes \emph{Elle pince souvent en plein air}. The quoted word in the edit \emph{pince} $\rightarrow$ \emph{peint} occurs exactly once. The Form margin (quoted word minus replacement) is $-4.50$, so the model favors \emph{peint} as the spoken form. The Necessity margin is $-1.56$. Both are negative, so the selector rejects the candidate. Sequential transcribed \emph{peint} and accepted the utterance. That acceptance becomes the final feedback.

\paragraph{Selection rule.}

We process each repeat independently, without the reference or the paired recording. Each quoted span must occur exactly once in the proposing model's normalized transcript. We remove shared boundary words only if the shorter edit remains unique and produces the same sentence. Verification uses two option orders per question, or four scores per candidate for the two checks. Both margins must be negative to veto a Joint proposal. For Sequential fallback both must be positive, and we choose the candidate with the largest minimum margin, breaking ties by output order.

\begin{table}[!htbp]
\centering\small\setlength{\tabcolsep}{4pt}
\renewcommand{\arraystretch}{1.10}

\textbf{A. Outcomes by policy}\par\smallskip

\begin{tabular*}{\linewidth}{@{\extracolsep{\fill}}lrrrrrr@{}}
\toprule
\textbf{Policy} & Repairs & Same & Miss & Alarm & Pair & Stable \\
\midrule
Sequential & 392 & 399 & 239 & 17 & 171 & 130 \\
Joint & 471 & 336 & 141 & 62 & 200 & 155 \\
\midrule
Locate & 484 & 371 & 144 & 54 & 206 & 180 \\
\midrule
Direct & 481 & 394 & 170 & 42 & 207 & 181 \\
Form only & 484 & 382 & 156 & 43 & 211 & 183 \\
Necessity only & 484 & 391 & 171 & 38 & 211 & 183 \\
Both & 488 & 376 & 150 & 49 & 210 & 183 \\
\bottomrule
\end{tabular*}

\medskip\textbf{B. Paired differences in percentage points}\par\smallskip

\centering\footnotesize\setlength{\tabcolsep}{2pt}
\renewcommand{\arraystretch}{1.14}
\begin{tabular*}{\linewidth}{@{\extracolsep{\fill}}lrrr@{}}
\toprule
\textbf{Comparison} & \textbf{Sentence repair} & \textbf{False alarm} & \textbf{Repeated miss} \\
\midrule
Form only vs. Locate & $0.00\;[-1.01, 0.91]$ & $-2.01\;[-3.27, -0.91]$ & $2.19\;[0.74, 3.87]$ \\
Necessity only vs. Locate & $0.00\;[-1.57, 1.26]$ & $-2.92\;[-4.68, -1.44]$ & $4.93\;[2.75, 7.47]$ \\
Both vs. Locate & $0.36\;[0.00, 0.82]$ & $-0.91\;[-1.70, -0.18]$ & $1.09\;[0.19, 2.18]$ \\
Both vs. Direct & $0.64\;[-0.28, 1.70]$ & $1.28\;[-0.36, 3.16]$ & $-3.65\;[-6.57, -1.10]$ \\
\midrule
Minimum vs. Direct & $0.00\;[-1.17, 1.22]$ & $-2.01\;[-3.09, -1.07]$ & $1.82\;[0.00, 3.82]$ \\
\bottomrule
\end{tabular*}

\caption{Verification policies on 548 pairs. Both yields the most repairs across 1,096 error trials. Same, Miss and Alarm count identical feedback, repeated acceptance of an error and any false alarm, respectively. Pair requires two repairs and two correct acceptances. Stable also requires identical error feedback. Same and Miss refer to error recordings, Alarm to controls. Panel B subtracts the second policy from the first on fixed proposals. Brackets give pointwise 95\% intervals from 10,000 family resamples. Minimum is a post hoc check.}
\label{tab:select}
\end{table}

\paragraph{Repeated pair success.}
Pair success requires two repairs and two correct acceptances. In Table~\ref{tab:select}, the two checks with fallback raise Joint's pair successes from 200 to 210 and stable successes from 155 to 183. Location and fallback account for six of the ten extra successes. The checks add four. Compared with Joint, the rule accepts nine more errors twice. Compared with Sequential, it flags 32 more correct recordings.

\paragraph{Discourse errors.}
All ten gains come from morphology (82 to 87), syntax (76 to 80) and register (17 to 18). Lexical and discourse successes stay at 12 and 13. For discourse, checking a supplied edit improves pair success from 9 to 27 of 54. Selecting among the tutor's own proposals leaves sentence repairs at 32 of 108. This gap motivates testing how often the tutor proposes a viable discourse repair in the first place.

\subsection{Verification on fixed proposals}\label{sec:ablation}
We rescore the same archived proposals on 548 complete pairs from 49 script families. Every selector uses the same candidate pool, span normalization and fallback order. Locate uses no verification score. Form only, Necessity only and Direct each use one question with both option orders. A nonnegative mean margin retains a Joint proposal, and a positive margin admits a Sequential fallback. The two-check rule scores each requirement separately, retaining a Joint edit when at least one margin is nonnegative and requiring both to be positive for a Sequential fallback. Thus the comparison varies both the questions and how their scores determine selection.
As Table~\ref{tab:select} shows, we can attribute 13 of the 17 additional repairs over Joint to location and fallback alone (471 to 484). The two checks add four more (488). Form alone and Necessity alone each preserve Locate's 484 repairs while reducing false alarms from 54 to 43 and 38, respectively.

Direct asks in one prompt whether the learner said the quoted words and the edit fixes a clear error. Asking separately and combining the scores reduces repeated misses from 170 to 150 ($-3.65$ percentage points, 95\% interval $-6.57$ to $-1.10$). Compared with Direct, \emph{Both} yields seven more repairs (481 to 488) and seven more false alarms (42 to 49). The intervals for these two differences span zero.

\paragraph{Selection thresholds.}
Applying edits to the proposing model's transcript gives 526 repairs for Locate, 521 for Form only, 519 for Necessity only, 516 for Direct and 526 for \emph{Both}. On the 122 pairs reserved for intervention evaluation, Direct and \emph{Both} each repair 118 of 244 error responses, with 9 and 12 controls flagged, respectively.

After examining these results we tested a stricter rule (Minimum). It requires both margins to be nonnegative to retain a Joint edit, with the same Sequential and final fallback rules. Minimum and Direct each yield 481 repairs. Table~\ref{tab:select} shows that Minimum flags 31 controls compared with 42 for Direct, but accepts 180 errors twice compared with 170.

\paragraph{Number of verification scores.}
Using one option order per check reduces the score count from four to two per candidate, matching Direct. Prompt lengths differ. The two orders yield 488 and 485 repairs, 48 and 50 false alarms, and 150 and 151 repeated misses. Relative to Direct, the repeated miss rate changes by $-3.65$ points $[-6.57,-1.10]$ and $-3.47$ points $[-6.38,-0.92]$, respectively.

\subsection{Generation checklist}\label{sec:prompt}
For the prompt comparison we use a separate Qwen3-Omni run with the same recordings, Sequential first turns and random seeds. From two additions evaluated on development families, we chose the checklist below. We append it to the diagnostic turn in Sequential and to the single instruction in Joint. Both original prompts already request a correction for each clear error.

\begin{quote}\small
Before answering, silently check agreement, verb forms, required words, word choice, form of address and logical consistency. Do not treat an optional improvement or uncertainty about the recording as a mistake. Report only well-supported errors. Use the smallest possible original fragment and the corresponding minimal replacement, with no unchanged surrounding phrase. For an omission, include one anchor word. Use a short rationale.
\end{quote}
Table~\ref{tab:prompt} compares the two prompts on the same pairs. Of 122 test pairs, 120 are complete under the original prompt and 119 under the checklist, with 118 shared across 11 families. Locate and \emph{Both} draw on both formats. The latter also uses four scores per candidate. Joint uses a single generation.

\begin{table}[!htbp]
\centering\footnotesize
\begin{tabular*}{.95\linewidth}{@{\extracolsep{\fill}}llrrrrr@{}}
\toprule
& & \multicolumn{2}{c}{Repairs /236} & \multicolumn{3}{c}{Pair outcomes /118} \\
\cmidrule(lr){3-4}\cmidrule(lr){5-7}
Prompt & Policy & Script & Transcript & False alarm & Success & Stable success \\
\midrule
Original & Joint  & 105 & 106 & 10 & 47 & 32 \\
 & Locate & 110 & 110 & 10 & 48 & 42 \\
 & Both   & 110 & 105 & 9 & 48 & 43 \\
\midrule
Checklist & Joint  & 108 & 106 & 10 & 47 & 34 \\
 & Locate & 114 & 112 & 9 & 47 & 38 \\
 & Both   & 114 & 108 & 8 & 48 & 39 \\
\bottomrule
\end{tabular*}
\caption{Prompt and selection comparisons. The checklist raises script repairs for every policy, but stable success falls for Locate and Both. All policies use the same 118 pairs. Repairs apply edits to the script or the proposing model's transcript. Success requires two repairs and two correct acceptances. Stable success also requires identical feedback on both error trials.}
\label{tab:prompt}
\end{table}

With the checklist, \emph{Both} gains 2.54 percentage points over Joint in script repairs (95\% family bootstrap interval 0.00 to 6.09) and 0.85 points in repeated pair success (0.00 to 2.54). Comparing \emph{Both} under the original prompt with Joint under the checklist gives a difference of 0.85 points in repeated pair success ($-6.14$ to $7.38$). The interval includes zero, and the policies use different amounts of inference.

\section{ReEdit Implementation and Ablation Studies}

\label{sec:selective}
\small

\paragraph{From intervention to prediction.}
Localizing a behavior can suggest a site for modifying it \citep{ye-etal-2025-claim,li-etal-2026-costom}. The outcome of interest here occurs several decisions downstream. If the verdict chiefly determines whether the model starts an edit, a verdict intervention should help where silence is the bottleneck. If a model conditions its replacement on its own quotation, a new quotation could elicit a better replacement even where the old quotation already allows one. We test these predictions separately.

\paragraph{An edit as a proposed action.}
For a transcript $x$, a quote $q$ and a replacement $r$, let $E(x,q,r)$ substitute $r$ for the unique occurrence of $q$ in $x$. At selection time, we require a single, nonempty, nonidentity edit that can be applied to the model's own transcript. We work in normalized words. Ambiguous or empty quotes do not qualify. At evaluation time we apply the original benchmark scorer to the selected answer, including its actual quotation. This scorer uses the error script for sentence repair and the annotated edit for exact repair. We never supply a reference or the control recording to the selector at test time.

\subsection{Revisiting an acceptance}
Let $x_0$ be the transcript of an accepted Joint answer. We consider the same model's Sequential answer on the same recording and repeat. It must propose one executable edit from $x$ to $y=E(x,q,r)$. We require $x_0\in\{x,y\}$. The first relation describes a disagreement about the same words. The second permits the accepted transcription to contain the result of the edit. This is a testable relation between two outputs. It does not establish when the change first occurred inside the model.

\paragraph{Audio evidence.}
We reuse 807 proposed edits, each queried on the error and control recordings with identical text. Questions ask which form was heard and whether correction is warranted. We also have a direct recommendation question. Two option orders per question yield 9,684 archived positions of dimension 2,048. For each of the first two questions we normalize the two residual vectors at layer index 38, average them, and normalize again. We fit a separate centered linear ridge regression to predict the error side ($+1$) versus the control side ($-1$). This label encodes the recording condition. It does not certify the proposed replacement.

The fit uses the training mean and ridge penalty $0.1\,\mathrm{tr}(XX^\top)/n$ for a centered design $X$ with $n$ training rows. A positive prediction from both readouts admits the alternative complete response. Each score is computed on a single recording. Training pairs, reversed orders, voices and repetitions from the same family stay together. No model weights change.

\paragraph{What the readout establishes.}
For fixed proposals, the form readout ranks the error version above its control in 738/807 pairs and the necessity readout in 770/807. These counts include repeated recordings. They measure separability in a verification prompt. Removing the necessity check leaves the primary repair and false-alarm totals unchanged. Table~\ref{tab:selective-controls} shows that removing the form check adds two false alarms. The data provide little evidence of an incremental benefit from the second readout.

\subsection{Revisiting an existing edit}
We freeze Qwen3-Omni's Joint verdict and transcript. Among 2,200 synthetic responses to error and control speech, 832 contain one diagnosis. We generate continuations under the model's original quote or its full transcript, keeping the error category and correction random stream fixed. A duplicate original-scope prompt reproduces its continuation. The duplicate serves only as a numerical check. We retain the original response for multiple reports, uncertainty and invalid outputs. The conservative rule also retains any original report that lacks an executable edit.

\begin{table}[!htbp]
\centering\small\setlength{\tabcolsep}{4pt}
\begin{tabular*}{\textwidth}{@{\extracolsep{\fill}}lrrrrrrrr@{}}
\toprule
Qwen3-Omni & Repairs & Gained & Lost & Exact & FA & Agree & Twice & Stable \\
\midrule
Original Joint &378&--&--&126&70&260&171&133\\
\textbf{Both checks} &\textbf{391}&16&3&\textbf{127}&70&262&181&136\\
\midrule
Only the original scope available &381&4&1&128&70&265&174&135\\
Only the full scope available &391&16&3&127&70&261&180&136\\
Unfiltered compatible reports &391&16&3&127&72&261&181&136\\
Raw verification logits &391&16&3&127&71&263&181&136\\
Omit form check &391&16&3&127&72&262&181&136\\
Omit necessity check &391&16&3&127&70&262&181&136\\
Structure features in ranker &389&12&1&127&70&263&178&136\\
Ranker without agreement requirement &395&22&5&126&70&260&181&134\\
\bottomrule
\end{tabular*}
\caption{ReEdit ablations. Offering only the full transcript as a fresh candidate matches the combined method's 391 repairs. Offering only the original span yields 381. Each lower row changes one part of the combined method. In the first two ablations the original response remains available alongside one fresh candidate. Each selector is refitted using only the offered scope. Repairs and exact hits have 848 error trials, FA has 848 paired controls, and agreement, two repairs and two repairs with matching feedback use 424 recordings.}
\label{tab:selective-controls}
\end{table}

\paragraph{Reading the proposed sentence.}
For each distinct executable outcome, we supply the audio again and put either the original or edited sentence in the same transcription field of a Sequential history. The model scores the first verdict token with the prefix held fixed. The direct score is the logit of \emph{error} minus the logit of \emph{acceptable}. The model prefers a new candidate only if its score is negative and lower than the original edit's score. We use the edited text as a hypothetical sentence. The recording always contains the original speech.

\paragraph{Learning which edits to trust.}
For candidate $i$, we train on utility $u_i$ equal to sentence success plus $0.25$ times exact success on error recordings. Candidates for a control have equal utility. We regress pairwise differences $u_i-u_j$ on corresponding feature differences, omitting ties and giving each informative trial total weight one. The 17 structural features describe candidate origin, executability, agreement on resulting sentences, normalized word lengths and edit distances. Eight further features encode the direct score, its change, sign and bounded transformations. We scale each feature by its training root mean square with a floor of 0.05. The ridge penalty is the mean squared row norm of the weighted design. We revise the initial answer only when this ranker and the direct comparison choose the same replacement slot.

\paragraph{Retention of the original response.}
Of 563 executable reports on errors, the original repairs 374. With the original as fallback for unavailable candidates, always taking the fresh local proposal gives 366, and always taking the full proposal gives 360. The selector yields 384, gaining 13 and losing three. We shuffle the 40 decisions to switch among 617 eligible reports, including 54 on controls. Preserving counts by scope, voice, family and candidate availability gives an expected net gain of 3.61, with the central 95\% of 10,000 random allocations between one and seven. This comparison is separate from sampling uncertainty.

\paragraph{Where the quotation matters.}
On the 67 initially failed, faithful trials with a feasible quote, 13 produce an executable success only under the full scope, one only under the original scope and four under both. In the 14 corresponding trials where the original quote precludes a repair, five yield an executable whole-sentence repair. On 357 faithful initial successes, the two fresh candidates succeed 342 and 338 times, respectively. The failed and successful groups are defined by initial behavior. The policy has no access to that partition.

For example, on \emph{Ce bruit me rendre fou}, replacing \emph{me rendre} with \emph{me rend fou} repeats \emph{fou}. A whole-sentence proposal restores \emph{Ce bruit me rend fou}. Conversely, on \emph{Il est arrivé lundi. La veille, mardi, il a commencé son stage}, a selected rewrite deletes the temporal connective and loses the target \emph{le lendemain mardi}. These outcomes use one reference.

\paragraph{Comparisons with direct intervention.}
Our initial test transferred attention outputs at layers 42--43 from the edited history to the unedited history before the verdict. A same-source copy checks numerical identity. A rotated perturbation provides a direction control. On 848 trials the transfer selects 383 repairs, rotation selects 376 and direct rereading selects 393. The last condition loses five prior successes and lowers exact hits from 126 to 121. All three leave the initial verdict fixed. Adding transfer features to the combined ranker yields 391 repairs, the same as adding rotated features. These results do not establish that the two layers mediate the revision gain.

\paragraph{Evaluation and uncertainty.}
We assign 49 families to five folds by sorting their identifiers by a fixed hash and cycling through folds. Both branches train on the other folds. The 13 net repairs correspond to $+1.53$ percentage points, with a paired family interval of $[0.47,2.74]$. The system loses no double repairs and adds ten. Agreement changes by two recordings ($[-0.76,1.78]$ points). The same 70 controls receive reports, with different executable actions on two. On all 1,100 assigned error trials we count failures as zero. Repairs increase from 471 to 490. False alarms remain 92/1,100 and exact hits increase from 169 to 171 on 1,098 eligible trials. We have no comparable new runs on natural speech for this system.

When training excludes both the test families and the test voice, repairs increase from 378 to 391 and false alarms from 70 to 71. Fitting on 25 pilot families and testing on the other 24 gives 199 to 203 repairs and 38 to 40 false alarms out of 418 each. A second historical split with 11 evaluation families yields 93 to 94 repairs and 19 false alarms in both conditions out of 198. These are overlapping internal checks. Intervals condition on fitted rules and do not adjust for repeated analyses or model selection.

\paragraph{Execution cost.}
In a new application the model must obtain a Sequential answer to check an acceptance. Of 1,346 original acceptances, 12 have a compatible Sequential proposal. Each such proposal requires four verification positions. The two readouts admit seven answers. Of 832 original single reports, 784 are executable. The ranker and reread agree to select the local candidate on 23 trials and the full candidate on 30. In total the system keeps the original slot on 2,140 of 2,200 trials. The experiment also generated alternatives for ineligible reports and ran duplicate and intervention controls. We report decisions under extra computation, without claiming a speedup.

\paragraph{Candidate availability.}
For each trial let $C$ contain the original response, the two scope continuations and the paired Sequential answer when available. The maximum repair count of any policy restricted to choosing from these answers is the number of trials for which at least one member of $C$ succeeds. Without any admission checks this count is 426/848. It falls to 404 when restricted to the two branches' eligible offers before verification. Of the 101 faithful trials only Gemini 3.5 Flash repairs, 25 have any successful Qwen answer in $C$, 17 have an eligible answer, and the system recovers 12. Improving selection alone leaves 76 of those misses unreachable.

\subsection{From the quotation to the proposal set}
\label{sec:proposal-audit}
\begin{figure}[!htbp]
\centering
\includegraphics[width=.96\linewidth]{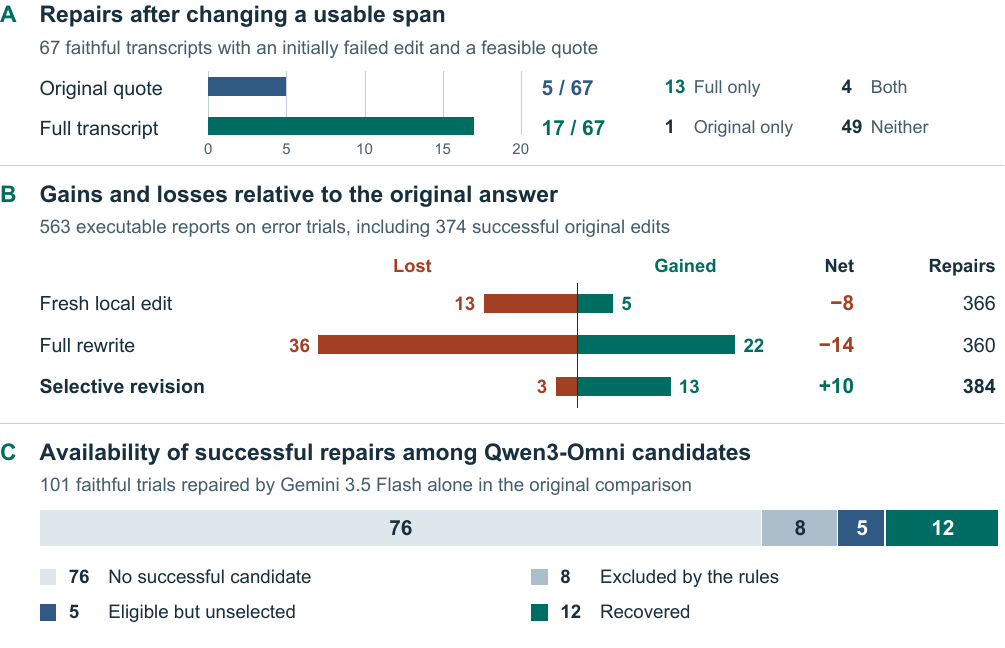}
\caption{Qwen3-Omni repair candidates and selection. A wider quotation recovers some missed repairs, but selection cannot recover a correction absent from every candidate. Three views of Qwen3-Omni on the shared error trials. A counts executable repairs with the first quotation and the full transcript as alternative prefixes. B includes all originally executable single reports, even when the transcript differs from the script. C follows the subset of original Gemini-only successes with both transcripts faithful. The three panels answer different questions and their denominators are not additive.}
\label{fig:scope-panel}
\end{figure}

\paragraph{Additional sampling and span choice.}
In Figure~\ref{fig:scope-panel}A, the same 67 trials receive both fresh continuations. The difference of 12 repairs is 17.91 points, with a family interval of $[6.38,37.50]$. Repeating the comparison on all 848 trials, with one extra candidate at a time and a refitted selector, gives 13 gains and three losses for the wider scope over the original scope ($+1.18$ points, $[0.34,2.19]$). Feedback agreement moves in the other direction, from 265 to 261 of 424. The budget matches the number of candidates. Full rewrites can require more generated tokens.

\paragraph{Three newly repaired utterances.}
We illustrate the three routes in Table~\ref{tab:deploy} with second-repeat examples from different script families. The labels below describe what the original answer permitted. The selector never sees these labels.

\begin{itemize}
\setlength{\itemsep}{2pt}
\item \textbf{An earlier acceptance.} On \emph{Nous allons prend des photos}, the model transcribes \emph{prendre} and accepts the result. The alternative preserves \emph{prend} and supplies the explicit correction \emph{prendre}. Both the exact and sentence criteria now succeed.
\item \textbf{An infeasible quote.} On \emph{Il raconte un blague}, the noun-only quote excludes the determiner. The selected rewrite, \emph{Il raconte une blague}, succeeds at sentence repair but misses the annotated local replacement. Changing only the replacement in the noun-only edit could never recover this reference.
\item \textbf{A feasible quote.} In \emph{Ce bruit me rendre fou}, replacing just \emph{me rendre} with \emph{me rend} would work. The original answer appends an extra \emph{fou}. The full rewrite produces one copy. This case distinguishes what a quote permits from what a model actually generates.
\end{itemize}

\paragraph{A cost hidden by the net gain.}
In \emph{Le concert débute à dix heures. Il commence donc le soir}, the initial answer replaces \emph{le soir} with \emph{le matin}. The selected rewrite changes \emph{débute} to \emph{commence} and leaves \emph{le soir} intact. It loses both criteria. We treat the scripted target as the evaluation convention and make no claim that a bare time expression uniquely determines a time of day.

\paragraph{A rule for overlapping boundaries.}
The duplicated \emph{fou} suggests a cheaper control. For a single uniquely located edit, we remove the longest overlap between the replacement and the words immediately outside the quote, retaining a nonempty change. Extending the quote over those words yields the same revised transcript. Both variants recover three of Qwen's 16 gains, including \emph{fou}, and lose none. Relative to this control, selective revision gains 13 repairs and loses three. Across the same 848 trials per model the rule adds four repairs for Phi, three for Voxtral, two for Gemini 3 Flash and none for the other three models. This post hoc comparison isolates a small class of mechanical errors.

\subsection{Sensitivity to edit presentation}
\label{sec:remaining}
\paragraph{Holding the proposed change constant.}
The reference edit can be short even when the model returns a complete sentence. As a sensitivity check, we remove matching words at the two ends of each edit, retaining the shortest nonempty pair whose quote occurs exactly once in the model's transcript. Ties remove more words on the left. We verify that each edit still yields the same sentence on that transcript. When the transcript differs from the script, shortening the quotation can change whether the edit applies to the script.

Applying this rule to Joint and ReEdit yields 383 versus 393 sentence repairs, 340 versus 351 exact hits and 150 versus 156 stable repairs. On trials with faithful transcripts, changing presentation alone never changes sentence success. Shortening Gemini 3.5 Flash's original edits raises its exact hits from 383 to 443 while leaving its 473 sentence repairs unchanged. We use the unaltered answers for the primary comparisons.

\section{Generalization across Models and Error Types}\label{sec:transfer}
\subsection{Transferring edit verification}
We first transfer the verification rule from Appendix~\ref{sec:hearing} to proposals from other models. We then examine ReEdit on Qwen3-Omni by error type and compare the edits available to different models.

\paragraph{Scoring and transfer.}
We count explicit stability only when both repeats make a definite decision and agree on the normalized feedback. The script score applies a proposal to the error script. The transcript score applies it to the proposing model's transcript and compares the result with the corrected script. On the 122 Qwen3-Omni pairs reserved for intervention evaluation, using both checks instead of Joint raises pair successes from 51 to 52 and script repairs from 114 to 118 of 244, while transcript repairs move from 115 to 114.

Using Qwen3-Omni to check Voxtral proposals raises script repairs from 311 to 351 of 1,080 and reduces controls flagged from 47 to 39 of 540. For Phi-4, script repairs rise from 173 to 258 of 906, but 422 of 453 controls still receive a false alarm. On learner speech we retain 236 UWI and 230 PAROLE recordings. Stable explicit feedback occurs on 75 UWI recordings under both policies and falls from 48 to 46 on PAROLE. Among learner targets that can be located uniquely, local repairs rise from 20 to 21 of 180 UWI opportunities and from 9 to 17 of 158 PAROLE opportunities.

\subsection{ReEdit by error type}
Table~\ref{tab:residual} breaks down the repair gains and losses across the five categories with written targets.

\begin{table}[!htbp]
\centering\small\setlength{\tabcolsep}{4pt}
\begin{tabular*}{\linewidth}{@{\extracolsep{\fill}}lrrrrrrrr@{}}
\toprule
& \multicolumn{6}{c}{Qwen3-Omni on the shared panel} & \multicolumn{2}{c}{Faithful subset}\\
\cmidrule(lr){2-7}\cmidrule(lr){8-9}
Category & Trials & Initial & Revised & Gain & Loss & FA & Gemini only & Missing word \\
\midrule
Morphology & 264 & 157 & 162 & 5 & 0 & 18 & 12 & 4\\
Syntax & 262 & 136 & 142 & 6 & 0 & 21 & 24 & 8\\
Lexical semantics & 164 & 29 & 29 & 0 & 0 & 22 & 3 & 2\\
Pragmatics and register & 58 & 24 & 28 & 4 & 0 & 3 & 17 & 5\\
Discourse & 100 & 32 & 30 & 1 & 3 & 6 & 45 & 32\\
\midrule
All & 848 & 378 & 391 & 16 & 3 & 70 & 101 & 51\\
\bottomrule
\end{tabular*}
\caption{ReEdit outcomes by error type. Morphology and syntax account for 11 of 16 gains. All three losses occur in discourse. Each row has as many correct controls as error trials. False alarms (FA) are unchanged in every row. The last two columns restrict attention to cases where both initial Joint transcripts reproduce the error script and only Gemini 3.5 Flash repairs it. The final column counts cases whose reference requires a word missing from the script and from all of Qwen's candidate texts, as defined below.}
\label{tab:residual}
\end{table}

\paragraph{A different mix of errors.}
All three losses occur in two discourse families. A post hoc check omitting both discourse and register leaves 690 trials. Repairs rise from 322 to 333 and false alarms remain at 61. Of the 337 remaining trials with identical faithful transcripts from both models, Gemini alone wins 39 and Qwen alone wins three. Thus the difference on faithful transcripts extends beyond the categories most likely to admit alternative phrasings.

\subsection{Candidate availability across models}

\paragraph{Failures after detection.}
On the 101 faithful trials won only by Gemini 3.5 Flash, Qwen3-Omni makes no report in 37. For the remaining 64, we enumerate all single edits that transform the error script into its paired reference. Changing only the replacement could suffice in 39 where changing only the quote could not. The reverse holds in two. Either field alone could suffice in eight, and both have to change in 15. These are constraints imposed by the reference. They give no estimate of how often a model will find a permitted edit. With Gemini 3 Flash as comparator, 79 of the 95 net wins also arise on identical faithful transcripts.

\paragraph{Upper bounds from available text.}
We give an oracle access to the reference and successively relax the choice among four answers. Let $x$ be a model transcript and $y$ the result of applying one of its edits. If $x=u q v$ and $y=u' r v'$, then an edit $q\to r$ lies on a minimum-cost word alignment whenever
\[
d(x,y)=d(u,u')+d(q,r)+d(v,v'),
\]
where $d$ is unit-cost Levenshtein distance. We allow every such interval with $q$ unique in $x$. This lets the oracle keep a useful part of a rewrite while discarding unrelated changes.

The original 426 successes rise to 434 with shorter displays and 440 if we allow the difference between Qwen's Sequential and Joint transcripts in either direction. Allowing aligned pieces of each proposed edit yields 453, or 456 including pieces of the transcript difference. Even these choices fall short of Gemini's 473. This bound depends on alignment. Allowing an arbitrary replacement substring from any transcript, correction or resulting sentence, with the quote supplied by the oracle, yields 666.

\paragraph{The limit of a single reference.}
For 51 of the 101 Gemini-only wins, at least one required word occurs nowhere in the error script, Qwen transcripts, proposed replacements or resulting sentences. These 51 trials cover 34 recordings in 14 families. Three discourse families account for 32 trials. We count normalized word forms and exclude rationales. The test measures the availability of reference wording. On \emph{Paul cherche son montre}, the missing word is \emph{sa}. In contrast, for \emph{Elle avait beaucoup révisé. Par conséquent, elle a raté son examen}, Qwen proposes \emph{Malgré cela} where the reference uses \emph{Pourtant}. Both express a concession. Our score gives credit only for the reference.

\end{document}